\documentclass{article} 
\usepackage{anchor_arxiv,times}

\usepackage{amsmath,amsfonts,bm}

\def\eqref#1{equation~\ref{#1}}

\def\1{\bm{1}}

\DeclareMathAlphabet{\mathsfit}{\encodingdefault}{\sfdefault}{m}{sl}
\SetMathAlphabet{\mathsfit}{bold}{\encodingdefault}{\sfdefault}{bx}{n}

\usepackage{hyperref}
\usepackage{url}
\usepackage{booktabs}
\usepackage{multirow}
\usepackage{xcolor}
\usepackage{graphicx}
\usepackage{enumitem}
\usepackage{amsmath,amssymb}
\usepackage{algorithm}
\usepackage{algpseudocode}
\usepackage{xspace}
\usepackage{wrapfig}
\usepackage{subcaption}
\usepackage{wrapfig}
\usepackage{booktabs} 
\usepackage{framed}
\newcommand{\method}{\textsc{Anchor}\xspace}

\usepackage{pifont}
\providecommand{\cmark}{\textcolor{green!55!black}{\ding{51}}}
\providecommand{\xmark}{\textcolor{red!70!black}{\ding{55}}}

\title{\textsc{Anchor}: Amortized KV-Cache Compaction\\for Procedural Skills}

\author{%
\textbf{Weixing Wang}$^{2,3}$\thanks{This work was done during an internship at Amazon.}\quad
\textbf{Kexin Wang}$^{1}$\quad
\textbf{Benjamin Bergner}$^{1}$\quad
\textbf{Shayan Jawed}$^{1}$\\
\textbf{Yinghan Zhao}$^{1}$\quad
\textbf{Bei Chen}$^{1}$\quad
\textbf{Jens Lehmann}$^{1}$\quad
\textbf{Cheng Wang}$^{1}$\\[0.6em]
$^{1}$Amazon\qquad
$^{2}$Hasso Plattner Institute\qquad
$^{3}$University of Potsdam\\[0.3em]
{\small\texttt{cwngam@amazon.de}, \small\texttt{weixing.wang@hpi.de}}
}

\begin{document}

\maketitle

\begin{abstract}
LLM agents increasingly rely on long procedural skills: prompts packaging tool schemas and invocation instructions that consume extensive context on every request. KV-cache compaction promises to reclaim this budget by emitting a compacted KV prefix for unseen skills in a single forward pass, yet existing methods perform poorly on procedural skills, producing missing or inaccurate tool calls. We identify a key training mechanism behind this, the \emph{anchoring effect}: when knowledge-preservation (reconstruction) and instruction-following (tool-calling) objectives are trained sequentially, the second stage erases most of what the first stage stored, leading to sub-optimal final tool-call accuracy. We therefore present \method (\textbf{A}mortized \textbf{N}eural KV \textbf{C}ompaction with \textbf{H}eld-\textbf{O}n \textbf{R}econstruction), an emitter network trained with on-policy distillation anchored by a low-weight reconstruction objective that keeps stored knowledge intact while improving tool-call fidelity. We also find that evaluating skill compaction also remains an open problem: on some existing agentic benchmarks, strong base models score nearly as well without the skill in context, leaving no headroom to measure what a compacted prefix preserves. We therefore propose \textsc{DomainBench}: $716$ tasks from $100$ procedural skills, answerable only with the skill in context and graded on tool calls at three nested granularity: tool name, argument keys, and argument values. At $4\times$ compaction \method recovers $65.1\%$ and $58.9\%$ of full-context tool-use fidelity on two LLM backbones against $5.5$--$45.0\%$ for four prior methods.
\end{abstract}

\section{Introduction}

Skill documents are becoming increasingly important for LLM agents to execute specialized work~\citep{sopbench2025,skill0_2025}. These skills often contain tool-calling knowledge like tool schemas, interaction templates and invocation instructions that LLM agents must follow~\citep{schick2024toolformer,qin2024toolllm,patil2023gorilla,react2023}, and we refer them as \emph{Procedural Skill}s. In real-world agent systems, such skills can be substantially long to sufficiently steer the system towards the optimized user experience~\citep{li2026skillsbenchbenchmarkingagentskills}. Holding these long procedural skills in plain KV-cache consumes extensive context window for every user request~\citep{pope2022}. To mitigate the problem, KV-cache compaction methods reclaim the context budget by compressing the skill KV cache into a fixed length prefix or at a given compression ratio. However, we empirically find that the existing methods do not optimize for tool-calling scenarios and thus perform poorly on compacting long procedural skills, leading to missing or inaccurate tool calls.

\begin{figure}[t]
\centering
\includegraphics[width=\textwidth]{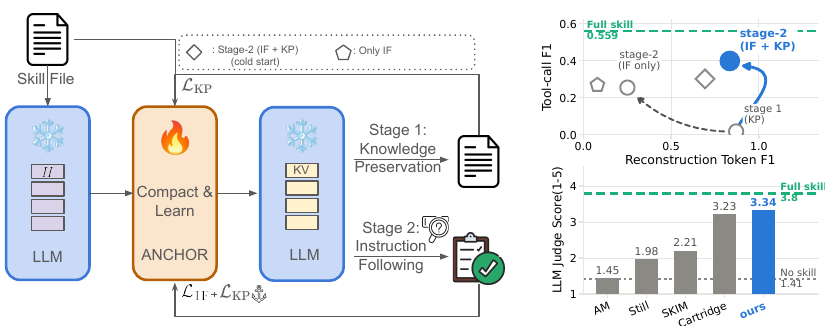}
\caption{\emph{Left:} Overview of the training pipeline. A frozen LLM encodes the skill file into per-layer hidden states $H$; \method reuses the base model's own key/value projections to emit a short KV prefix that seeds the same frozen LLM. $\mathcal{L}_{\mathrm{KP}}$ asks the model to regenerate the document from the prefix (knowledge-preservation), and $\mathcal{L}_{\mathrm{IF}}$ asks it to emit the right tool call (instruction-following). \emph{Top right:} the two objectives are in tension if trained sequentially. IF-only stage 2 erases the stored knowledge, whereas keeping reconstruction active (IF $+$ KP) reaches higher tool-call $F_1$ and holds the reconstruction token $F_1$ stage~1 established; training from scratch (open markers) reach neither. \emph{Bottom right:} on the same held-out suite, an LLM judge ($1$--$5$) places \method at $3.34$ against a full-context reference of $3.8$ and a no-skill floor of $1.41$, ahead of four tuned compaction baselines.}
\label{fig:overview}
\end{figure}

To fill this gap, we propose to meta-trains an emitter network to produce a compacted KV cache for procedural skills in a single forward pass. This amortization allows fast adaption to unseen procedural skills and thus is a more realistic setting~\citep{mu2023,ge2024,autocompressor2023,beacon2024,still2026} than per-document optimization~\citep{cartridges2025,cartridges_scale2026}. We adopt a two-stage training pipeline where the first stage focuses on preserving the knowledge in the skill document and the second stage trains for instruction-following. Crucially, we observe a tension between these two learning tasks. We find that when the two stages are performed sequentially, the instruction-following task erases most of the knowledge-preservation ability built from the first stage within the early steps. This is problematic because verbatim knowledge-preservation is important essentially for tool-calling skills~\citep{bet2025,rcapsule2025}. Based on the insight, we propose \method (\textbf{A}mortized \textbf{N}eural KV \textbf{C}ompaction with \textbf{H}eld-\textbf{O}n \textbf{R}econstruction). As shown in Figure~\ref{fig:overview}, keeping the knowledge-preservation objective active at second stage sufficiently fixes the above problem, retaining reconstruction token F1 to the level where the first stage left it and improving the final instruction-following performance. Our discovery also resonates with the study of catastrophic forgetting~\citep{mccloskey1989,kirkpatrick2017ewc} and continual-learning~\citep{xuhong2018l2sp, rebuffi2017icarl}.

A second gap is the absence of a reliable evaluation setup for procedural skill compaction. First, on existing skill usage benchmarks a skill in context sometimes barely moves the agent above the no-skill baseline due to the advancing tool-calling ability of the base model~\citep{sweskills2026,skillsdonthelp2026,agentdiff2026}. As a result, there is no headroom to show how much a compacted KV prefix can still preserve. Second, few benchmarks measure the tool-call correctness at the granularity which the skill file specifies. Mostly a tool-call is graded by an LLM judge or simple success rate~\citep{qin2024toolllm,guo2024stabletoolbench}, providing limited insight into the diagnosis signal. We therefore present \textsc{DomainBench}, which places the base model genuinely on the performance floor and grades the performance at three granularity levels of tool name, argument keys and argument values. We carefully curate $716$ tasks from $100$ procedural skills and the base model without the skill documents has a F1 score below $0.003$ on average, while the full-context reference lifts the score over $0.75$. In that range \method recovers $65.1\%$ and $58.9\%$ of full-context tool-use fidelity at $4\times$ compaction on our two backbones, against $5.5\%$ to $45.0\%$ for four previous methods at the same level of compaction. \method also shows strong compaction capability on two public agentic benchmarks, exceeding the best baseline on each backbone by $5.0$--$11.7$ points on the benchmark metrics. We also show that our approach performs on par with the per-skill optimized method on a long document information retrieval benchmark. On two further public benchmarks with human-written documents, MedCalc-Bench~\citep{khandekar2024medcalc} and APIBench~\citep{patil2023gorilla}, \method is the best compactor in $4$ of $6$ settings and the only one that never falls below the no-document baseline. Our contributions are as follows.
\begin{itemize}[leftmargin=*,itemsep=2pt,topsep=2pt]
\item We study the \emph{anchoring effect} in KV-cache compaction for procedural skills: training instruction-following on top of a finished knowledge-preservation stage erases what was stored, undermining the final performance.
\item We propose \textsc{DomainBench}, $716$ procedural tasks graded on tool-call fidelity at three nested granularities, the tool name, the argument keys and the argument values, and answerable only with the skill in context.
\item We propose \method, an amortized compaction model that emits a per-layer KV prefix for a frozen base model in one forward pass. Extensive experiments across two LLM backbones, four benchmarks and four previous compaction methods demonstrate the superior performance of \method, scoring the best on 6 out of 8 experiment setting, and on $4$ of $6$ further settings with human-written documents.
\end{itemize}

\section{Related Work}
\label{sec:related}

\textbf{Compacting KV caches.} Different studies have explored various approaches to compact KV caches, covering both training-free and training-based methods. Attention Matching compacts a cache in a training-free manner~\citep{zweiger2026}. Its values are synthesized in closed form, but its keys remain a subset of the original ones. It sits in a line of cache surgery research direction that prunes, evicts, or merges a cache that already exists~\citep{zhang2024h2o,li2024snapkv,xiao2024streaming,selkv2026,keepkv2025}, whose limits are being charted as a rate-distortion problem~\citep{rd_survey2026} and whose performance is sensitive to the queries~\citep{queryvis2026}. Cartridges~\citep{cartridges2025}, instead treats the cache as free parameters and distills a corpus into them by gradient descent in the manner of context distillation~\citep{snell2022}, and extending to collections of documents~\citep{cartridges_scale2026}. But for every new document a new round of training is needed, making this approach not practicable for fast changing skill content.

\textbf{Amortized compaction.} Amortized methods instead meta-train one emitter and run only one forward pass per new document. SKIM learns to compress procedural skills into adaptive soft tokens through a compactor and a LoRA adapter for the base model~\citep{skim2026}. Activation Beacon interleaves beacon tokens that condense a long context into
per-layer activations, reusable across queries with the base frozen~\citep{beacon2024}. KV-Distill amortizes selection
itself, training a scorer to decide which original rows survive and an additional LoRA~\citep{kvdistill2024}, so it carries both the rate bound of selection and a modified consuming model. Still is the closest predecessor to our approach, which utilizes a per-layer Perceiver to synthesize compressed KVs~\citep{still2026}. However, the output artifact is fixed in length and the focus remains knowledge-level compaction. \method fills the gap by training for length-adaptive procedural skill KV compaction. Table~\ref{tab:related} places the methods we discuss on four axes that matter for this setting.

\begin{table}[t]
\centering
\caption{\textbf{Method comparison.} \textbf{Amortized} means the method generalizes to unseen documents in a
single forward pass. \textbf{KV-param} means it emits key--value states directly. \textbf{Procedural} means it targets or evaluates procedural tool-use tasks with executable scoring. \textbf{Length-adaptive} means the emission budget scales with document length rather than occupying a fixed token count. Rows in bold are the four methods we select as baselines. We choose SKIM over Activation Beacon and KV-Distill because it is a follow-up work directly targeting procedural skills.}
\label{tab:related}
\small
\resizebox{\textwidth}{!}{%
\begin{tabular}{lcccc l}
\toprule
\textbf{Method} & \textbf{Amortized} & \textbf{KV-param} & \textbf{Procedural} & \textbf{Length-adaptive} & \textbf{Core mechanism} \\
\midrule
\textbf{Attention Matching [ICML26]} & \xmark & \cmark & \xmark & \cmark & Key selection $+$ Value synthesization \\
\textbf{Cartridges [ICLR26]} & \xmark & \cmark & \xmark & \xmark & Per-Context gradient descent on KV \\
\midrule
\textbf{SKIM [arXiv 2026.06]} & \cmark & \xmark & \cmark & \cmark & Adaptive soft tokens learning \\
Activation Beacon [ICLR2025] & \cmark & \cmark & \xmark & \cmark & Per-layer beacon activations \\
KV-Distill[arXiv 2025.03] & \cmark & \cmark & \xmark & \cmark & Trained scorer selects $+$ LoRA refines \\
\textbf{Still [arXiv 2026.06]} & \cmark & \cmark & \xmark & \xmark & Per-layer Perceiver cross-attention \\
\midrule
\textbf{\textsc{Anchor} (ours)} & \cmark & \cmark & \cmark & \cmark & Windowed pool $+$ linear head \\
\bottomrule
\end{tabular}%
}
\vspace{-1mm}
\end{table}

\section{Method}
\label{sec:method}

\subsection{Setup}

Let $\theta$ be a frozen LLM with $n$ layers and hidden dimension $d$. A \emph{procedural skill} $c$ is a token sequence of length $L_c = |c|$. Given a query $q$, the standard approach samples a response $y=(y_1,\ldots,y_T)$ from $p_\theta(y\mid c,q)$. We train an emitter with parameters $\phi$ to map the skill to a compact per-layer cache
\begin{equation}
\mathcal{Z}_\phi(c)
    = \left(\big(K_\phi^\ell(c),V_\phi^\ell(c)\big)\right)_{\ell=0}^{n-1},
\label{eq:emitted-cache}
\end{equation}
where each key and value tensor contains $m=m(c;r)$ active slots (defined in ~\eqref{eq:content_scale}). The goal is
\begin{equation}
p_\theta\!\left(\,\cdot\mid \mathcal{Z}_\phi(c),q\right)
    \;\approx\;
 p_\theta\!\left(\,\cdot\mid c,q\right),
\label{eq:compaction-goal}
\end{equation}
with only $\phi$ optimized and $\theta$ fixed.

\subsection{Architecture}

\begin{wrapfigure}{r}{0.5\textwidth}
\centering
\includegraphics[width=\linewidth]{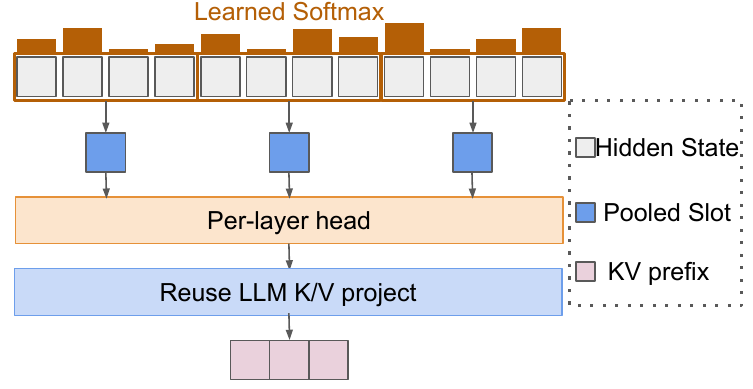}
\caption{The skill's hidden states are partitioned into disjoint windows and are average-pooled wrt. a learned softmax weights. A linear per-layer head reshapes each slot (~\eqref{eq:delta}), and the base model's frozen key and value projections turn the slots into cache entries, which keeps synthesized entries on the manifold attention expects.}
\label{fig:arch}
\end{wrapfigure}

The compaction pipeline can be decomposed into four steps.

\textbf{(1) Encoding.} The frozen LLM first reads $c$ in one pass and we record the hidden state of every token $t$ at layer $\ell$ as $h^{\ell}_t \in \mathbb{R}^{d}$. Stacking gives $H \in \mathbb{R}^{L_c \times n \times d}$.

\label{sec:pool}
\textbf{(2) Length-adaptive windowed pooling.} Given ratio $r$, the slot budget is
\begin{equation}
m_i \;=\; \left\lceil L_c / r \right\rceil,
\label{eq:content_scale}
\end{equation}
so the artifact scales with document length rather than occupying a fixed budget. The reduction is where information is lost, so it is where we place learned capacity. Let $\mathcal{W}_j$ be slot $j$'s window over the real tokens; each slot is a weighted sum over its own window, with weights from a scorer $s_\psi$:
\begin{equation}
p^{\,\ell}_j \;=\; \sum_{t \in \mathcal{W}_j} \frac{\exp\!\big(s_\psi(h^{0}_t)_\ell\big)}{\sum_{t' \in \mathcal{W}_j} \exp\!\big(s_\psi(h^{0}_{t'})_\ell\big)} \; h^{\ell}_t ,
\qquad s_\psi(h) = W_\psi h + b_\psi,
\label{eq:winpool}
\end{equation}
with $W_\psi \in \mathbb{R}^{n \times d}$ and $b_\psi\in\mathbb{R}^n$. The scorer is shared across slots, while its $n$ output coordinates provide layer-specific scores. Zero-initializing $W_\psi$ and $b_\psi$ makes weighting uniform, so the initial operator is exactly windowed mean pooling.

\textbf{(3) Emission head.} The emission head contains an affine transform with  $W \in \mathbb{R}^{n \times d \times d}$ plus a residual to each layer's pooled slots:
\begin{equation}
\widetilde{p}^{\,\ell}_j \;=\; p^{\,\ell}_j + W_\ell \, p^{\,\ell}_j + b_\ell .
\label{eq:delta}
\end{equation}
$W_\ell$ and $b_\ell$ are shared across slots with zero-initialization. The scorer decides what enters a slot, and the emission head determines how the pooled state is updated.

\label{sec:kvroute}
\textbf{(4) Cache construction.} Let $\widetilde P^\ell=(\widetilde p_1^\ell,\ldots,\widetilde p_m^\ell)$. We route these states through the frozen base LLM. Although the slots are new, every emitted key and
value traverses the same layer norm and projections as a real token, so the result lies on the manifold
attention expects. Slots carry no positional encoding because pooled slots do not correspond to token
positions and our ablations show the prefix is content-addressable rather than order-addressable. 

\subsection{Training objective}
\label{sec:training}
All cross-entropy terms use the standard token-level autoregressive loss. We upweight tokens belonging to schema identifiers (tool names and argument keys) by $\alpha{=}3$.

\paragraph{Stage 1: Knowledge preservation.} \begin{equation}
\mathcal{L}_{\mathrm{KP}}(\phi)
    = \mathbb{E}_{c}\!\left[
      \operatorname{CE}\!\left(
        c\mid\mathcal{Z}_\phi(c)\right)\right],
\label{eq:stage1}
\end{equation}
where reconstruction is teacher-forced over all $L$ document tokens and only the emitter parameters $\phi$ are updated.

\paragraph{Stage 2: Instruction following with a reconstruction anchor.}
Warm-started from stage 1, we distill the instruction-following signals into the emitted cache. For each training triple $(c,q,y^*)$, the current student first produces an on-policy rollout $\widetilde y=(\widetilde y_1,\ldots,\widetilde y_{\widetilde T})\sim p_\theta(\cdot\mid \mathcal{Z}_\phi(c),q)$. At rollout step $t$, define teacher and student next-token distributions over vocabulary item $v$ on the \emph{same} history:
\begin{align}
p_{\mathrm{T},t}(v)
    &=p_\theta\!\left(v\mid c,q,\widetilde y_{<t}\right),
&
p_{\mathrm{S},t}^{\phi}(v)
    &=p_\theta\!\left(v\mid q,\widetilde y_{<t},\mathcal{Z}_\phi(c)\right).
\label{eq:teacher-student}
\end{align}
The on-policy distillation loss is the mean forward KL along this rollout:
\begin{equation}
\mathcal{L}_{\mathrm{KD}}(\phi)
    =\mathbb{E}_{(c,q),\,\widetilde y}\!\left[
      \frac{1}{\widetilde T}\sum_{t=1}^{\widetilde T}
      D_{\mathrm{KL}}\!\left(
        p_{\mathrm{T},t}\,\middle\|\,p_{\mathrm{S},t}^{\phi}\right)
      \right].
\label{eq:onpolicy-kd}
\end{equation}
The rollout is sampled without differentiating through its discrete tokens; gradients enter through the student's scores in ~\eqref{eq:onpolicy-kd}. Because an initially weak student may visit unhelpful trajectories, a separate teacher-forced pass supplies exact supervision on the gold response:
\begin{equation}
\mathcal{L}_{\mathrm{gold}}(\phi)
    =\mathbb{E}_{(c,q,y^*)}\!\left[
      \operatorname{CE}\!\left(
        y^*\mid \mathcal{Z}_\phi(c),q\right)\right].
\label{eq:gold-ce}
\end{equation}
Finally, Stage 2 replays the same whole-document reconstruction objective on its skill examples:
\begin{equation}
\mathcal{L}_{\mathrm{anchor}}(\phi)
    =\mathbb{E}^{\mathrm{stage2}}_{c}\!\left[
      \operatorname{CE}\!\left(
        c\mid\mathcal{Z}_\phi(c)\right)\right].
\label{eq:anchor}
\end{equation}
The complete objective is
\begin{equation}
\underbrace{\mathcal{L}_{\mathrm{IF}}}_{\text{instruction following}}
    =\mathcal{L}_{\mathrm{KD}}+\lambda\mathcal{L}_{\mathrm{gold}},
\qquad
\mathcal{L}_{\mathrm{stage2}}
    =\mathcal{L}_{\mathrm{IF}}
     +\mu\underbrace{\mathcal{L}_{\mathrm{anchor}}}_{\text{knowledge preservation}}.
\label{eq:stage2}
\end{equation}
Thus, the KL and gold terms teach behavior, while the low-weight anchor prevents the emitted cache from losing the decodable skill content acquired in Stage 1. We set $\lambda{=}1$ and $\mu{=}0.2$ in our experiments. Each training row has one gold answer, and only $\mathcal{L}_{\mathrm{gold}}$ pulls the student toward that reference. $\mathcal{L}_{\mathrm{KD}}$ uses no reference: it matches the student to the teacher reading the full skill on the student's own samples, so it rewards any solution the teacher would produce. Appendix~\ref{app:extra-gold} shows that the gold term also helps when task completion is judged by LLMs that accept alternative valid solutions.

\subsection{Training data}
\label{sec:data}

Training can be done on any data that provides samples as (skill or
instruction$(c)$, task$(q)$, ground truth$(y^*)$) tuples. We construct a dataset from various sources, including Super-NaturalInstructions~\citep{wang2022super}, Unnatural Instructions~\citep{honovich2023unnatural}, and a large synthetic corpus of procedural skills we build from xLAM~\citep{xlam2024,liu2024apigen}. To construct the synthetic corpus, we start from an xLAM training-family toolset, use Gemma-4-31B-it to propose additional in-domain tools, retain only well-formed JSON schemas with unique tool names, and render the accepted tools into a structured procedural skill $c$. Conditioned on $c$, Gemma then proposes a task $q$ and simulates an agentic trajectory to produce the grounded answer $y^*$. Qwen3.6-35B-A3B cross-validates each task and answer, after which deterministic checks enforce schema validity, required arguments, cross-call referential integrity, response grounding, and task-type conformance. Queries are globally deduplicated and evaluation families are held out from training. Across the four sources, the resulting full training corpus contains over $61$k unique skill files and $640{,}833$ task--answer pairs; Appendix~\ref{app:trainingdata} gives the full breakdown. This dataset is used to train \method and the baseline methods as well.

\section{\textsc{DomainBench}}

\begin{wrapfigure}{r}{0.40\textwidth}
\centering
\includegraphics[width=\linewidth]{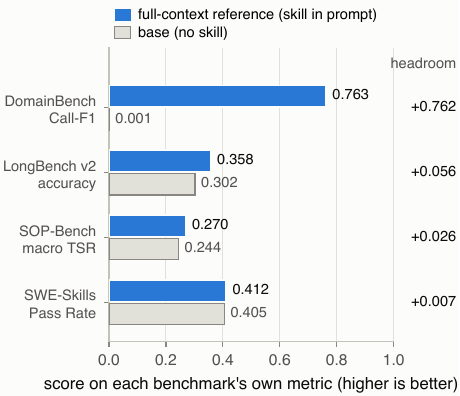}
\caption{Headroom on each benchmark's own metric evaluated on Qwen3-4B. Only \textsc{DomainBench} leaves a range wide enough to separate compaction methods.}
\label{fig:headroom}
\end{wrapfigure}

\textsc{DomainBench} answers the question of whether a compacted skill still steers behavior,
and it is built with two properties existing benchmarks lack. The first is sufficient headroom. The tested base models scores on average below $0.003$ F1 without the skills in context , while the same model reading the skill files in context reaches $0.763$ on Qwen3-4B and $0.825$ on Gemma-4-E4B. Any nonzero score is therefore attributable to the compacted document rather than to parametric knowledge. Figure~\ref{fig:headroom} shows that the two conditions differ by $0.056$ on \textsc{LongBench~v2}, $0.026$ on \textsc{SOP-Bench}, and $0.007$ on \textsc{SWE-Skills-Bench}. The second property is granularity. We grade a call the way a skill document specifies it, by tool name, then argument keys, then argument values, which localizes \emph{where} compaction fails instead of collapsing the failure into one pass or fail.

To construct \textsc{DomainBench}, we carefully curate $716$ tasks over $100$ procedural skills. Each skill document is opening with an identity, then a framework of interaction rules, then a typed API specification of the tools, and closing with numbered operating instructions. Tasks are generated from each skill's available tool set, summing up to $436$ single tool-call tasks and $280$ multi tool-call tasks. We leverage the strong gemma-4-31B-it to generate skill files, tasks, and also answers. Every task and answer must then survive a three-judge majority vote and is finally audited by a human annotator. A predicted tool call is compared to gold at three nested levels. \textbf{Tool} requires the tool name to match, \textbf{Schema} additionally requires the argument-key set to match, and \textbf{Call} additionally requires every argument value to match, so \textbf{Call} $\leq$ \textbf{Schema} $\leq$ \textbf{Tool}. Values are compared character-exactly after whitespace and case normalization at every level. Although \textsc{DomainBench} skills are synthesized by the same teacher as part of the training split, we guarantee the tool-families are distinct and thus prevent the data leakage problem. The tools are not invented from scratch: each skill is built around a tool family of the xLAM function-calling dataset~\citep{liu2024apigen}, and synthesis lets us control the quality and complexity of the tasks while keeping the headroom above. Call-$F_1$ is order-free by design; Appendix~\ref{app:extra-order} adds an order- and dependency-aware evaluation, and Appendix~\ref{app:extra-schema} a schema-only baseline that receives the tool definitions without the procedural instructions. \textsc{DomainBench} is released at \url{https://huggingface.co/datasets/phoeniwwx/DomainBench}.

\label{sec:domainbench}

\section{Experiments}
\label{sec:experiments}

\paragraph{Baselines and benchmarks.}
We choose four methods from Table~\ref{tab:related} as baselines. Attention
Matching (AM)~\citep{zweiger2026} selects a subset of keys and synthesizes the corresponding values so as to best match the full-context attention output and mass; Cartridges~\citep{cartridges2025} runs gradient descent on learnable KV parameters per document; Still~\citep{still2026} meta-trains an amortized per-layer Perceiver compactor; and
SKIM~\citep{skim2026} compacts skill files into soft tokens rather than into cache entries. Each baseline is swept on our  training set and reported at its best configuration. Our primary benchmark is \textsc{DomainBench}; we additionally report results on three public benchmarks: \textsc{SWE-Skills-Bench}~\citep{sweskills2026}, real agentic coding in which each task's requirement document is graded by pytest suites generated from its acceptance criteria and executed in a container; \textsc{SOP-Bench}~\citep{sopbench2025}, seven domains of multi-turn procedure following with expert-written SOPs, scored
by pass rate, which we macro-average over domains; and \textsc{LongBench~v2}~\citep{longbench2024}, adversarial four-way multiple choice that tests factual long-context recall. Detailed protocols are in Appendix~\ref{app:setup}. Section~\ref{sec:beyond} further reports MedCalc-Bench~\citep{khandekar2024medcalc} and APIBench (TF Hub)~\citep{patil2023gorilla}, whose documents are human-written.

\paragraph{Implementation.}
Our backbones are Qwen3-4B-Instruct-2507~\citep{qwen3} and Gemma-4-E4B-it~\citep{gemma4}. Gemma-4 interleaves $35$ sliding-window layers with $7$ full-attention layers and we expose the compacted cache only to the full-attention layers that own a KV cache (Appendix~\ref{app:setup} gives the layer coverage of every method). Decoding uses nuclear sampling, and all training and evaluation ran on $8{\times}$H200 nodes. Unless stated otherwise, we compact at a ratio of $r{=}4$ for \method and AM; the three methods with a fixed emission length use $768$ tokens, an effective ratio around $4$ on \textsc{DomainBench}; Appendix~\ref{app:extra-still} controls this budget difference against \textsc{Still}. \method, SKIM and Still are trained for an identical budget of $7{,}200$ global steps, while Cartridges follows its default per-document recipe. Other details are reported in Appendix~\ref{app:baseline-hp}. 

\subsection{Main Results}
\label{sec:main}

Table~\ref{tab:allmodels} reports the overall comparison across all settings. On \textsc{DomainBench}, the four baselines recover between $5.5\%$ and $45.0\%$ of the available headroom, and they perform differently on two backbones: Cartridges is the strongest baseline on Qwen3-4B at $45.0\%$ yet the second weakest on Gemma-4-E4B at $18.3\%$, whereas SKIM moves in the opposite direction, from $31.6\%$ to $37.5\%$. \method recovers $65.1\%$ and $58.9\%$, exceeding the best baseline on each backbone by $+0.153$ and $+0.176$ Call-$F_1$. Table~\ref{tab:dbv3-canonical} breaks these results down by metric. AM already fails at tool naming, the coarsest of the three levels. This likely reflects the difficulty of retaining a complete procedural specification by selection alone: for declarative knowledge, retaining the right keywords can already preserve much of what a document says, whereas a procedural skill demands more than that. Among the trained baselines, SKIM and Cartridges perform comparably, indicating that an amortized compactor is not necessarily inferior to per-context optimization. \method remains the strongest method throughout, and tasks requiring multiple tool calls are generally harder than single-call ones.

\begin{table}[t]
\centering
\caption{Compaction fidelity across four benchmarks. Scores are averaged from 3 seeded runs. Recovery is $max((\mathrm{score}-\mathrm{base})/\lvert\mathrm{reference}-\mathrm{base}\rvert\times100\%,0)$. On \textsc{SWE-Skills} no methods can exceed base, so we report $\Delta$ base instead. \textbf{Bold} indicates the best skill method and
\underline{underline} the second-best.}
\label{tab:allmodels}
\small

\newcommand{\resultscore}[1]{\ensuremath{#1}}
\newcommand{\resultbest}[1]{\ensuremath{\mathbf{#1}}}
\newcommand{\resultsecond}[1]{\ensuremath{\underline{#1}}}
\newcommand{\recovery}[1]{\ensuremath{#1}}
\newcommand{\recoverybest}[1]{\ensuremath{\mathbf{#1}}}
\newcommand{\recoverysecond}[1]{\ensuremath{\underline{#1}}}

\resizebox{\textwidth}{!}{%
\begin{tabular}{lcccccccc}
\toprule
& \multicolumn{2}{c}{\textsc{DomainBench}}
  & \multicolumn{2}{c}{\textsc{SOP-Bench}}
  & \multicolumn{2}{c}{\textsc{LongBench~v2}}
  & \multicolumn{2}{c}{\textsc{SWE-Skills-Bench}} \\
\cmidrule(lr){2-3}\cmidrule(lr){4-5}\cmidrule(lr){6-7}\cmidrule(lr){8-9}
\textbf{Method}
& Call-F1 & Recovery
& Macro TSR & Recovery
& Accuracy & Recovery
& Pass Rate & $\Delta$ base \\
\midrule

\multicolumn{9}{l}{\textbf{ \texttt{Qwen3-4B-Instruct-2507}}} \\
\cmidrule(l){1-9}

Base (no skill)
& \resultscore{0.001} & \recovery{0.0\%}
& \resultscore{0.244} & \recovery{0.0\%}
& \resultscore{0.302} & \recovery{0.0\%}
& \resultscore{0.405} & \recovery{0.000} \\

Full-context reference
& \resultscore{0.763} & \recovery{100.0\%}
& \resultscore{0.270} & \recovery{100.0\%}
& \resultscore{0.358} & \recovery{100.0\%}
& \resultscore{0.412} & \recovery{0.007} \\
\cmidrule(l){1-9}

Attention Matching
& \resultscore{0.072} & \recovery{9.3\%}
& \resultscore{0.078} & \recovery{0\%}
& \resultsecond{0.341} & \recoverysecond{69.6\%}
& \resultscore{0.118} & \recovery{-0.287} \\

Still
& \resultscore{0.125} & \recovery{16.3\%}
& \resultsecond{0.253} & \recoverysecond{34.6\%}
& \resultscore{0.328} & \recovery{46.4\%}
& \resultsecond{0.239} & \recoverysecond{-0.166} \\

SKIM
& \resultscore{0.242} & \recovery{31.6\%}
& \resultscore{0.241} & \recovery{0\%}
& \resultscore{0.311} & \recovery{16.1\%}
& \resultscore{0.157} & \recovery{-0.248} \\

Cartridges
& \resultsecond{0.344} & \recoverysecond{45.0\%}
& \resultscore{0.211} & \recovery{0\%}
& \resultbest{0.351} & \recoverybest{87.5\%}
& \resultscore{0.211} & \recovery{-0.194} \\

\method
& \resultbest{0.497} & \recoverybest{65.1\%}
& \resultbest{0.307} & \recoverybest{242.3\%}
& \resultscore{0.337} & \recovery{62.5\%}
& \resultbest{0.356} & \recoverybest{-0.049} \\
\midrule

\multicolumn{9}{l}{\textbf{\texttt{Gemma-4-E4B-it}}} \\
\cmidrule(l){1-9}

Base (no skill)
& \resultscore{0.002} & \recovery{0.0\%}
& \resultscore{0.196} & \recovery{0.0\%}
& \resultscore{0.211} & \recovery{0.0\%}
& \resultscore{0.422} & \recovery{0.000} \\

Full-context reference
& \resultscore{0.825} & \recovery{100.0\%}
& \resultscore{0.368} & \recovery{100.0\%}
& \resultscore{0.345} & \recovery{100.0\%}
& \resultscore{0.438} & \recovery{0.016} \\
\cmidrule(l){1-9}

Attention Matching
& \resultscore{0.047} & \recovery{5.5\%}
& \resultscore{0.031} & \recovery{0\%}
& \resultscore{0.232} & \recovery{15.7\%}
& \resultscore{0.101} & \recovery{-0.321} \\

Still
& \resultscore{0.231} & \recovery{27.8\%}
& \resultscore{0.201} & \recovery{2.9\%}
& \resultscore{0.247} & \recovery{26.9\%}
& \resultsecond{0.233} & \recoverysecond{-0.189} \\

SKIM
& \resultsecond{0.311} & \recoverysecond{37.5\%}
& \resultscore{0.185} & \recovery{0\%}
& \resultscore{0.224} & \recovery{9.7\%}
& \resultscore{0.135} & \recovery{-0.287} \\

Cartridges
& \resultscore{0.153} & \recovery{18.3\%}
& \resultsecond{0.221} & \recoverysecond{14.5\%}
& \resultbest{0.301} & \recoverybest{67.2\%}
& \resultscore{0.194} & \recovery{-0.228} \\

\method
& \resultbest{0.487} & \recoverybest{58.9\%}
& \resultbest{0.271} & \recoverybest{43.6\%}
& \resultsecond{0.278} & \recoverysecond{50.0\%}
& \resultbest{0.344} & \recoverybest{-0.078} \\
\bottomrule
\end{tabular}%
}
\end{table}

\method also remains strong on the two public agentic benchmarks. On \textsc{SOP-Bench}, AM and SKIM emit prefixes noisy enough to leave the model worse off than the no-skill base. On \textsc{SWE-Skills-Bench}, no method produces a compacted skill that helps the base model, which we attribute to the difficulty of the benchmark and to the density of code blocks in its documents. \method nevertheless incurs the smallest regression; since the full skill itself adds only $0.007$ pass rate over no skill on Qwen3-4B, this benchmark mainly measures how much a compacted skill degrades the agent. We further find that existing KV-compaction methods perform well on \textsc{LongBench~v2}, a long-context knowledge-recall benchmark; although \method is not trained for such tasks, it performs on par with the best baselines. Section~\ref{sec:beyond} and Appendix~\ref{app:extra} report further experiments beyond these four benchmarks.

\begin{table}[tbh]
\centering
\footnotesize
\setlength{\tabcolsep}{2.5pt}
\caption{Call-$F_1$ is broken out over tasks whose gold sequence is a \emph{single} call and those requiring \emph{multiple} calls. Recovery is $100(\mathrm{Call}-\mathrm{base})/(\mathrm{oracle}-\mathrm{base})$. \method is shown at both $r{=}4$ and $r{=}8$.
\textbf{Bold} indicates the best skill method and \underline{underline} the second-best.}
\label{tab:dbv3-canonical}
\begin{tabular}{@{}l r r r r r r@{}}
\toprule
 & & & \multicolumn{3}{c}{Call-F1} & \\
\cmidrule(lr){4-6}
Method & Tool-F1 & Schema-F1 & all & single & multi & Recovery \\
\midrule
\multicolumn{7}{l}{\textbf{\texttt{Qwen3-4B-Instruct-2507}}}\\
Base (no skill) & 0.009 & 0.001 & 0.001 & 0.001 & 0.001 & 0.0 \\
full-context reference & 0.944 & 0.805 & 0.763 & 0.783 & 0.732 & 100.0 \\
AM ($r{=}4$) & 0.164 & 0.101 & 0.072 & 0.078 & 0.063 & 9.3 \\
Still & 0.219 & 0.149 & 0.125 & 0.130 & 0.117 & 16.3 \\
SKIM & 0.433 & 0.263 & 0.242 & 0.244 & 0.239 & 31.6 \\
Cartridges & 0.410 & 0.366 & \underline{0.344} & 0.363 & 0.314 & 45.0 \\
\method ($r{=}4$) & 0.613 & 0.531 & \textbf{0.497} & 0.518 & 0.464 & 65.1 \\
\method ($r{=}8$) & 0.520 & 0.424 & 0.325 & 0.344 & 0.295 & 42.5 \\
\midrule
\multicolumn{7}{l}{\textbf{\texttt{Gemma-4-E4B-it}}}\\
Base (no skill) & 0.009 & 0.002 & 0.002 & 0.000 & 0.005 & 0.0 \\
full-context reference & 0.918 & 0.867 & 0.825 & 0.865 & 0.763 & 100.0 \\
AM ($r{=}4$) & 0.138 & 0.083 & 0.047 & 0.060 & 0.026 & 5.5 \\
Still & 0.301 & 0.274 & 0.231 & 0.234 & 0.226 & 27.8 \\
SKIM & 0.441 & 0.360 & 0.311 & 0.355 & 0.242 & 37.5 \\
Cartridges & 0.317 & 0.219 & 0.153 & 0.160 & 0.142 & 18.3 \\
\method ($r{=}4$) & 0.557 & 0.499 & \textbf{0.487} & 0.529 & 0.422 & 58.9 \\
\method ($r{=}8$) & 0.446 & 0.375 & \underline{0.334} & 0.353 & 0.304 & 40.3 \\
\bottomrule
\end{tabular}
\end{table}

\begin{figure}[t]
\centering
\includegraphics[width=\textwidth]{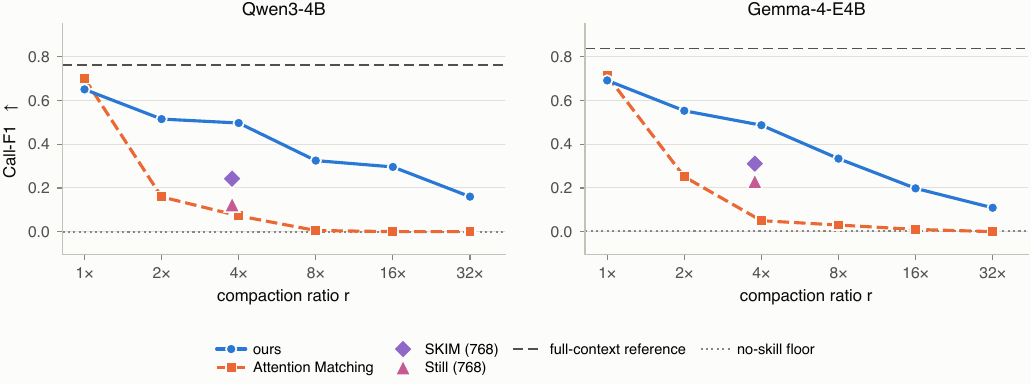}
\caption{Compaction ratio against Call-F1 on \textsc{DomainBench}, for both backbones. \method and AM scale their budget with document length and so trace a curve; SKIM and \textsc{Still} emit a fixed number of entries and appear as horizontal lines.}
\label{fig:ratecurve}
\end{figure}

Figure~\ref{fig:ratecurve} traces Call-$F_1$ against the compaction ratio on \textsc{DomainBench}. At $1\times$, AM and \method perform at roughly the same level, around $85\%$ of the full-context reference. Beyond $2\times$, however, AM degrades sharply on both backbones, whereas \method declines more gradually. This reinforces the observation that retaining only a fraction of the context is damaging for procedural skills and indicates further investigation. The fixed-length methods SKIM and \textsc{Still} operate at an effective ratio of $4\times$ and perform comparably to, or slightly better than, \method at $8\times$.

\label{sec:beyond}

\begin{table}[t]
\centering
\caption{Third-party benchmarks with human-written documents (accuracy). \textbf{Bold} marks the best compaction method in each row.}
\label{tab:extra-public}
\small
\resizebox{\textwidth}{!}{%
\begin{tabular}{llccccccc}
\toprule
\textbf{Backbone} & \textbf{Benchmark} & \textbf{No doc.} & \textbf{Full doc.} & \textbf{AM} & \textbf{\textsc{Still}} & \textbf{SKIM} & \textbf{Cartridges} & \textbf{\method ($r{=}4$)} \\
\midrule
\multirow{3}{*}{\texttt{Qwen3-4B}}
& MedCalc-Bench & 0.354 & 0.822 & 0.185 & 0.327 & 0.115 & \textbf{0.694} & 0.635 \\
& APIBench TF Hub, request's card & 0.127 & 0.896 & 0.000 & 0.111 & 0.000 & 0.258 & \textbf{0.283} \\
& APIBench TF Hub, domain's cards & 0.120 & 0.301 & 0.001 & 0.253 & 0.000 & 0.239 & \textbf{0.262} \\
\midrule
\multirow{3}{*}{\texttt{Gemma-4-E4B}}
& MedCalc-Bench & 0.367 & 0.827 & 0.342 & 0.046 & 0.231 & 0.100 & \textbf{0.522} \\
& APIBench TF Hub, request's card & 0.286 & 0.965 & 0.079 & 0.241 & 0.000 & 0.128 & \textbf{0.369} \\
& APIBench TF Hub, domain's cards & 0.295 & 0.588 & 0.219 & 0.253 & 0.000 & \textbf{0.421} & 0.361 \\
\bottomrule
\end{tabular}%
}
\end{table}

\textbf{Human-written documents.} To test documents written by people and applications outside our training distribution, we add MedCalc-Bench~\citep{khandekar2024medcalc} and APIBench (TF Hub)~\citep{patil2023gorilla}, the latter with either the requested API's card or all cards of its domain as the document (Appendix~\ref{app:extra-public}). \method is the best compaction method in $4$ of $6$ settings and second to the per-document Cartridges in the other two (Table~\ref{tab:extra-public}). It is also the only compaction method that never falls below the no-document baseline, which, together with \textsc{SOP-Bench}'s expert-written SOPs, indicates that the gains are not specific to synthetic skills.

\textbf{Order, schemas and task completion.} Call-$F_1$ is order-free, so we evaluate the $76$ order-dependent \textsc{DomainBench} tasks with one call per round, where a call receives a tool result only if it matches a remaining gold call: \method solves $0.301$ of them, against $0.103$ for Cartridges and at most $0.040$ for the other baselines (full context $0.437$). A schema-only baseline that receives the tool definitions but no procedural instructions reaches Call-$F_1$ $0.329$, below \method's $0.497$, and adding the schemas verbatim to \method's prompt raises it further to $0.565$). Under three LLM judges that accept alternative valid solutions, including gpt-oss-120b from a model family not used to build the gold, \method completes $0.41$--$0.49$ of the tasks against at most $0.24$ for the other compaction methods, and the method ranking matches Call-$F_1$ (Appendix~\ref{app:extra-judges}).

\textbf{Efficiency.} On one H200, \method compacts a skill in $138$ ms, $49$ ms more than full context baseline. And it retains $102.6$ MiB of KV per skill against $422.1$ MiB for full context, adds $0.88$ GiB of emitter weights, and matches full context's TTFT and decoding speed after the build; Cartridges needs $487$ s of training per skill (Appendix~\ref{app:extra-efficiency}).

\begin{figure}[t]
    \centering
    \begin{subfigure}[t]{0.48\textwidth}
        \centering
        \includegraphics[width=\linewidth]{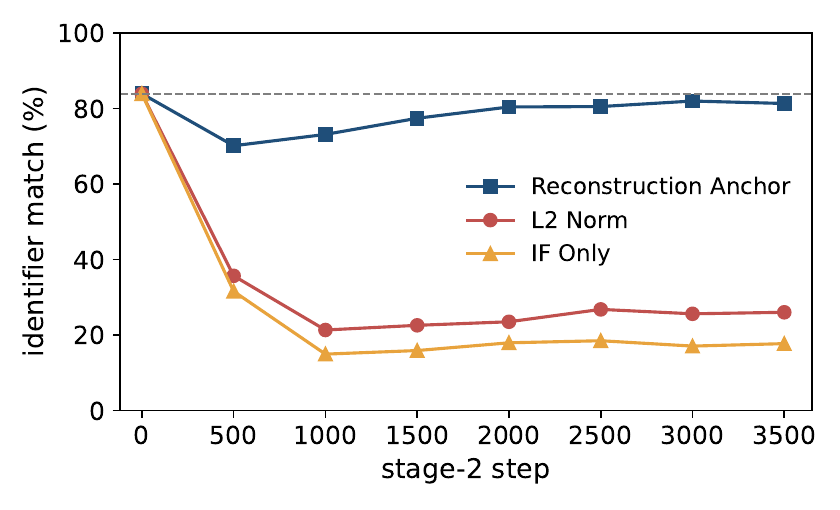}
        \caption{}
        \label{fig:analysis_traj}
    \end{subfigure}
    \hfill
    \begin{subfigure}[t]{0.48\textwidth}
        \centering
        \includegraphics[width=\linewidth]{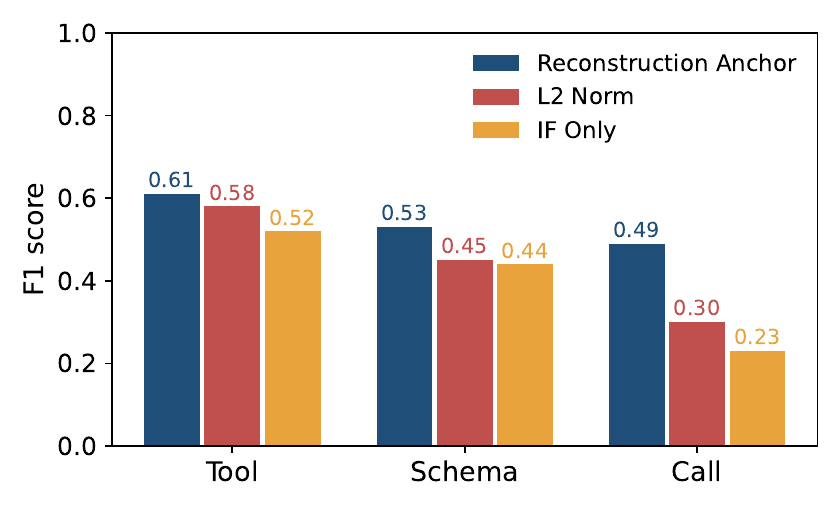}
        \caption{}
        \label{fig:analysis_headline}
    \end{subfigure}
    \caption{All experiments are warm-started from the same stage 1 checkpoint and are evaluated on \textsc{DomainBench}. (a) measures knowledge-preservation across Stage 2; identifier match percentage tells how many critical words (tool name, argument key and values) are matched when the skill document is reconstructed from the emitted prefix. (b) compares the final F1 scores of different anti-drift constraints.}
    \label{fig:analysis}
\end{figure}

\subsection{Analysis: What the Anchor Does}
\label{sec:anchoring}

The objective of Section~\ref{sec:training} keeps knowledge preservation active while Stage 2 distills
behavior into the prefix. We interrogate that choice through three questions: \emph{when} preserved knowledge is lost, \emph{whether} retaining it changes downstream behavior, and \emph{whether} the mechanism is reconstruction in particular or anti-drift regularization of any kind. Figure~\ref{fig:analysis_traj} shows that the stored knowledge is lost early in Stage 2 but is recovered once the anchor is present, while the remaining arms stay flat for the rest of training. Figure~\ref{fig:analysis_headline} shows that the anchored arm surpasses the instruction-following-only arm at every level of granularity, and most markedly on the fine-grained Call-$F_1$, where it more than doubles the score. Beyond the reconstruction anchor, we also implement a generic $L_2$-norm variant; it outperforms the unconstrained arm but still trails the explicit anchor by a wide margin. We therefore conclude that an explicit anchor preserves the knowledge acquired in the earlier stage, and that this preservation translates into better downstream performance. We also see that without the anchoring term our method performs similar to SKIM and worse than Cartridges. This means that the superior performance of \method is largely achieved by the training objectives.

\subsection{Ablations}
\label{sec:ablations}

\begin{wraptable}{l}{0.5\textwidth}
\centering
\caption{Ablations on training objectives. Note that the last two blocks are warm started from stage-1 init.}
\label{tab:ablation_stages}
\small
\resizebox{\linewidth}{!}{%
\begin{tabular}{l|cccc}
\toprule
\textbf{Condition} & Judge $\uparrow$ & Tool $\uparrow$ & Schema $\uparrow$ & Call $\uparrow$ \\
\midrule
Base (no skill) & \textit{1.41} & \textit{0.000} & \textit{0.000} & \textit{0.000} \\
Full-context reference & \textit{3.80} & \textit{0.802} & \textit{0.667} & \textit{0.559} \\
Stage-1 init  & 1.47 & 0.034 & 0.034 & 0.017 \\
Stage-2 cold start  & 2.98 & 0.486 & 0.391 & 0.311 \\
\midrule
\multicolumn{5}{l}{\emph{Terms on and off}} \\
\midrule
$\mathcal{L}_{\mathrm{KD}}$ & 2.20 & 0.164 & 0.045 & 0.034 \\
$\mathcal{L}_{\mathrm{gold}}$ & 2.90 & 0.364 & 0.221 & 0.152 \\
$\mathcal{L}_{\mathrm{KD}}+\mathcal{L}_{\mathrm{anchor}}$ & 2.52 & 0.266 & 0.158 & 0.147 \\
$\mathcal{L}_{\mathrm{gold}}+ \mathcal{L}_{\mathrm{anchor}}$& 3.02 & 0.492 & 0.362 & 0.254 \\
$\mathcal{L}_{\mathrm{KD}} + \mathcal{L}_{\mathrm{gold}}$& 3.01 & 0.474 & 0.324 & 0.254 \\
$\mathcal{L}_{\mathrm{KD}} + \mathcal{L}_{\mathrm{gold}} + \mathcal{L}_{\mathrm{anchor}}$& \textbf{3.34} & \textbf{0.580} & \textbf{0.471} & \textbf{0.398} \\
\midrule
\multicolumn{5}{l}{\emph{Anchor weight $\mu$}} \\
\midrule
$\mu{=}0.4$ &3.35 &0.564 & 0.414&0.325\\
$\mu{=}0.6$ &3.24 &0.432 &0.347 & 0.298\\
$\mu{=}0.8$ & 3.21& 0.475& 0.379&0.262\\
\bottomrule
\end{tabular}
}
\end{wraptable}

We now ablate our architectural and training-objective choices. All experiments use Qwen3-4B-Instruct-2507 at a $4\times$ compaction ratio and are evaluated on a held-out test set; judge scores are assigned by gemma-4-31B-it on a $1$--$5$ scale, assessing whether the model follows the given natural or unnatural instructions, and Tool/Schema/Call-$F_1$ follow the protocol introduced above. This held-out set is sampled from the same four training sources of Section~\ref{sec:data}, with its skills and tool families excluded from training, so it isolates the effect of each design choice under a distribution matched to training; its absolute values are consequently not comparable with the \textsc{DomainBench} results of Table~\ref{tab:dbv3-canonical}, which additionally carry a domain shift. Table~\ref{tab:ablation_stages} presents the ablation over loss terms and objective choices. Neither KL alone nor gold-CE alone performs well; adding the anchor term on top of either lifts every metric, a fourfold improvement in the case of KL alone. The combination of all three terms is the best configuration. The anchor is also most effective at a low weight: raising $\mu$ from $0.2$ to $0.8$ increasingly harms performance.

\begin{wraptable}{r}{0.5\textwidth}
\centering
\caption{Training and architecture choices.}
\label{tab:ablation_policy}
\small
\resizebox{\linewidth}{!}{%
\begin{tabular}{l|cccc}
\toprule
\textbf{Condition} & Judge $\uparrow$ & Tool $\uparrow$ & Schema $\uparrow$ & Call $\uparrow$ \\
\midrule

\multicolumn{5}{l}{\emph{KL direction}} \\
\midrule
Forward & \textbf{2.20} & \textbf{0.164} & \textbf{0.045} & \textbf{0.034} \\
Reverse & 1.60 & 0.073 & 0.006 & 0.000 \\
\midrule
\multicolumn{5}{l}{\emph{\method input}} \\
\midrule
$H$ & \textbf{3.34} & \textbf{0.580} & \textbf{0.471} & \textbf{0.398}\\
original $K \Vert V$ & 3.00 & 0.469 & 0.345 & 0.315 \\
\midrule
\multicolumn{5}{l}{\emph{Positional embedding}} \\
\midrule
NoPE &\textbf{3.34} & \textbf{0.580} & \textbf{0.471} & \textbf{0.398}\\
RoPE & 3.15 &0.490 &0.401 & 0.374\\
\midrule
\multicolumn{5}{l}{\emph{Pooling strategy}} \\
\midrule
w. $s_\psi$ &\textbf{3.34} & \textbf{0.580} & \textbf{0.471} & \textbf{0.398}\\
w/o. $s_\psi$ & 3.28 &0.520 &0.45 & 0.334\\
\bottomrule
\end{tabular}
}
\end{wraptable}

Table~\ref{tab:ablation_policy} ablates the key architectural design choices. First, in our setting forward KL is substantially better than the reverse KL used in SDFT~\citep{sdft2026}. We attribute this to the fact that reverse KL is most effective once the student already produces meaningful outputs for the teacher to grade on, whereas our student is very weak at the beginning; we therefore adopt the forward direction and add a ground-truth forcing path. Second, pooling the encoder's \emph{hidden states} rather than the base model's own $K \Vert V$ keeps all operations in a space that the per-layer head can still reshape, which leads to better performance on every metric. We also find that positionless embedding for the compacted slots performs better than RoPE on every metric, probably because the shortened prefix becomes now more content-addressable rather than position-addressable. Finally, leaving out the learned weights for pooling does not cost the LLM judge score much but affects the actual tool-calling metrics a lot, meaning that the weights we learned is more useful for actual procedural actions than general instruction following.

\section{Conclusion}

LLM agents increasingly rely on procedural skill documents, yet we find that existing KV-cache compaction methods handle them poorly on both instruction-following and  tool-calling fidelity. Prior work has separately studied amortized KV synthesis, procedural soft-token compression, and reconstruction-based latent compression. We show that, for amortized KV compaction of unseen procedural skills, behavior distillation rapidly erases schema information, and that retaining reconstruction during this stage substantially improves executable tool-call fidelity. We also address the absence of a benchmark that offers both fine-grained tool-call evaluation and a clear headroom between the full-context reference and the no-skill base, and propose \textsc{DomainBench} to fill that gap. Evaluated on two backbones and four benchmarks, \method recovers $65.1\%$ and $58.9\%$ of full-context fidelity at $4\times$ compaction, the strongest result among the methods we compare.

\subsection*{AI use statement}

In this work, we used generative AI tools for generating synthetic data for training and for benchmark. Data generation prompts are hand-written then refined by LLMs. Benchmark data are cross-validated by human annotators, while training data is validated by another LLM. We also use LLMs to aid paper writing in terms of grammar and writing check.
We have reviewed all AI-assisted work. We did not use AI tools for idea formulation and literature review. We take responsibility for the final content of this work, including text, claims or artifacts produced with the aid of generative AI.

\newpage

\bibliography{references}
\bibliographystyle{anchor_arxiv}

\appendix

\definecolor{promptgray}{gray}{0.95}
\newenvironment{promptbox}[1]
  {\par\addvspace{0.6em}\noindent{\small\textbf{#1}}\par\nobreak\vspace{0.2em}%
   \colorlet{shadecolor}{promptgray}%
   \begin{shaded}\footnotesize\ttfamily\raggedright\obeylines}
  {\end{shaded}\addvspace{0.6em}}

\section{\textsc{DomainBench} Construction}
\label{app:domainbench}

Here we describe how \textsc{DomainBench} (Section~\ref{sec:domainbench}) was built and scored. The
proposed benchmark is the $716$-task set reported throughout the paper: $436$ single-call and $280$
multi-call tasks over $100$ held-out procedural skills. Those $716$ tasks are the survivors of a $1{,}200$-task
authored pool, filtered first by an LLM-judge panel and then by human annotators
(Table~\ref{tab:db-funnel}).

\paragraph{Skill documents.}
Skills are drawn from $48$ xLAM tool families in the validation split, held out from every training
family. Each skill document is synthesized to resemble a deployed one and contains an agent identity
preamble, a Persona block binding one of $6$ personas at the skill level, an Interaction
Framework stating behavioral rules, a TypeScript API specification rendered from the family's tool
schemas (median $18$ tools per skill, minimum $3$), and numbered Operating Instructions. Documents span
$756$ to $4{,}130$ tokens with a median of ${\approx}3{,}543$. Skills, tasks and candidate gold annotations were
generated with Gemma-4-31B-it~\citep{gemma4} served via vLLM at temperature $0.4$. Each
skill is assigned one of $15$ instruction wrappers.

\paragraph{Task authoring.}
We author $12$ tasks per skill, $1{,}200$ in total, balanced by construction into $600$ \emph{single}
tasks, whose gold answer is one tool call, and $600$ \emph{multi} tasks, whose gold answer is two or more calls in sequence, where they could be either dependent or independent. Tasks are generated from the skill's own exposed tool set, so every task is answerable from the document alone. Authoring deliberately over-produces: we target a final set that is correct rather than large, and accept
a substantial rejection rate at the two filtering stages below.

\paragraph{LLM-judge filtering.}
Every task and its candidate gold call sequence must first pass a three-judge majority vote
($2\times$Gemma-4-31B-it at temperatures $0.0$ and $0.4$, plus $1\times$Qwen3-32B): a
task is retained only if at least two of three judges confirm the gold sequence is correct and complete
given the skill and the query. A deterministic persona-consistency check then removes tasks whose gold
response violates the assigned persona's constraints, and fabrication-prone domains were dropped
wholesale. This stage is a cheap recall-oriented filter: it removes clearly broken items so that human
effort is spent on the plausible remainder.

\paragraph{Human annotation.}
Every task surviving the judge panel is then adjudicated by human annotators, and only tasks they accept
enter the released set. Annotators see the full skill document, the query, the candidate gold call
sequence, and the rendered tool schemas, and complete the form of Table~\ref{tab:db-annotation}. Each row is a single binary judgement about one property, so that a rejection is attributable to a named cause rather than to overall impression. An item is accepted only if every check passes; annotators may not edit a gold sequence, so a repairable item is rejected and re-authored
rather than corrected. Each item is annotated by $3$ annotators with disagreements resolved
by adjudication, and inter-annotator agreement on the accept/reject decision is Fleiss' $\kappa = 0.73$.

\begin{table}[h]
\centering
\caption{Human annotation form. One row per check; an item is accepted only if all six pass. The
right-hand column gives the rejection reason recorded when a check fails.}
\label{tab:db-annotation}
\small
\begin{tabular}{@{}rp{0.52\textwidth}l@{}}
\toprule
\# & \textbf{Check (annotator answers yes / no)} & \textbf{Recorded reason} \\
\midrule
1 & Is the query answerable using only the tools and rules in this skill document? & out-of-scope \\
2 & Is the query unambiguous, i.e.\ does it determine the gold call sequence uniquely? & underspecified \\
3 & Does every call in the gold sequence name a tool that this document exposes? & bad tool name \\
4 & Does every call supply exactly the required argument keys for that tool's schema? & bad argument keys \\
5 & Is every argument value derivable from the query, the document, or a prior call's result? & ungrounded value \\
6 & Does the gold sequence comply with the Interaction Framework and the assigned persona? & rule violation \\
\midrule
\multicolumn{2}{@{}l}{\textbf{Decision}} & accept / reject \\
\bottomrule
\end{tabular}
\end{table}

\begin{table}[h]
\centering
\caption{\textsc{DomainBench} filtering funnel. The released benchmark is the final row.}
\label{tab:db-funnel}
\small
\begin{tabular}{@{}lrrr@{}}
\toprule
\textbf{Stage} & \textbf{Single} & \textbf{Multi} & \textbf{Total} \\
\midrule
Authored ($12$ tasks $\times$ $100$ skills) & 600 & 600 & 1{,}200 \\
Retained after three-judge majority vote & 496 & 315 & 811 \\
Retained after human annotation (released) & \textbf{436} & \textbf{280} & \textbf{716} \\
\bottomrule
\end{tabular}
\end{table}

\noindent Multi-call tasks are rejected roughly twice as often as single-call tasks, which is why the
released set is unbalanced ($436$ / $280$) although authoring was balanced ($600$ / $600$). The dominant
rejection causes on multi-call items are checks 5 and 6 of Table~\ref{tab:db-annotation}: a chain whose
later arguments are not in fact determined by earlier results is not a valid dependency test.

\paragraph{Metrics.}
\label{app:metrics}
A prediction is a \emph{set} of tool calls, not a single label, because a task may require several calls
and each call carries several arguments. Scoring is therefore set-based, and fully deterministic with no
LLM judge in the loop. Set-based matching ignores the order of calls by design; Appendix~\ref{app:extra-order} evaluates order and dependencies explicitly. For a task with gold call set $G$ and predicted call set $P$, and a match
predicate $\pi$, let $M_\pi$ be a maximum one-to-one matching between $P$ and $G$ in which matched pairs
satisfy $\pi$. The one-to-one constraint means repeating a correct call cannot inflate the score. We then
report the standard set $F_1$,
\begin{equation}
\mathrm{Prec}_\pi = \frac{|M_\pi|}{|P|},
\qquad
\mathrm{Rec}_\pi = \frac{|M_\pi|}{|G|},
\qquad
F_1^\pi = \frac{2\,\mathrm{Prec}_\pi\,\mathrm{Rec}_\pi}{\mathrm{Prec}_\pi + \mathrm{Rec}_\pi},
\label{eq:setf1}
\end{equation}
with $F_1^\pi = 0$ when $P$ is empty, and macro-average over the $716$ tasks. Reporting $F_1$ rather than
an exact-match indicator is what makes partial credit on multi-call tasks meaningful, and it is what makes
over-prediction costly: a model that emits extra calls is penalized through precision, which an
exact-match or recall-only score would not capture.

The three reported metrics are the same $F_1$ under three nested predicates:
\begin{itemize}[nosep,leftmargin=1.5em]
    \item \textbf{Tool}: $\pi$ holds when the predicted call's tool name equals the gold call's.
    \item \textbf{Schema}: \textbf{Tool} holds \emph{and} the predicted call's argument-key set equals gold's.
    \item \textbf{Call}: \textbf{Schema} holds \emph{and} every argument value matches, compared
    character-exactly after whitespace and case normalization.
\end{itemize}
\noindent Each level adds exactly one constraint, so $\pi_{\textbf{Call}} \Rightarrow
\pi_{\textbf{Schema}} \Rightarrow \pi_{\textbf{Tool}}$. Any matching feasible at a tighter level is
feasible at a looser one, hence $|M_{\textbf{Call}}| \leq |M_{\textbf{Schema}}| \leq
|M_{\textbf{Tool}}|$ and therefore $\textbf{Call-}F_1 \leq \textbf{Schema-}F_1 \leq \textbf{Tool-}F_1$
on every task and after averaging. The nesting is diagnostic: the Tool$\rightarrow$Schema drop
isolates argument-naming errors and the Schema$\rightarrow$Call drop isolates value errors, which
localizes \emph{where} a compaction method degrades.

\paragraph{Verified no-skill floor.}
In the base condition, with no skill document in context, every evaluated model scores
Call-$F_1 \leq 0.002$ and Schema-$F_1 \leq 0.002$ across every protocol and backbone we tried. Without the specification, models cannot guess domain-specific API signatures, which establishes a true floor and rules out leakage from
parametric knowledge. That floor is what makes \emph{recovery},
$(\text{method}-\text{base})/(\text{reference}-\text{base})$, well defined in
Tables~\ref{tab:allmodels} and~\ref{tab:dbv3-canonical}. Because the no-skill model also lacks the API definitions, this floor does not separate procedural knowledge from access to the tool schemas; Appendix~\ref{app:extra-schema} adds a schema-only baseline for that comparison.

\section{Training Data Construction}
\label{app:trainingdata}

Stage-1 and Stage-2 train on a blend of four sources (Table~\ref{tab:data-blend}), totalling
$640{,}833$ training samples. Splits are held out by xLAM tool \emph{family}, so no evaluated skill
shares a family with a trained one.

\begin{table}[h]
\centering
\caption{Training data blend. All four sources share the same row schema (skill, query, gold tool calls,
simulated tool results, grounded response). \emph{Skill tokens} reports skill-document length;
\emph{Tools/skill} is the median number of callable tools exposed per skill.}
\label{tab:data-blend}
\small
\begin{tabular}{lrrcc}
\toprule
\textbf{Dataset} & \textbf{Rows} & \textbf{Families} & \textbf{Skill tokens} & \textbf{Tools/skill} \\
\midrule
\textsc{xlam\_compact} & 5{,}849 & ${\sim}800$ & 756--4{,}130 & 18 (med.) \\
\textsc{superni\_compact} & 27{,}184 & 700 & 400--2{,}000 & 8 (med.) \\
\textsc{unnatural\_compact} & 52{,}800 & n/a & 300--1{,}500 & 6 (med.) \\
\textsc{synth\_million} & 555{,}000 & ${\sim}800$ & 2{,}000--10{,}000 & 19 (med.) \\
\midrule
\textbf{Total} & \textbf{640{,}833} & --- & \multicolumn{2}{c}{median ${\sim}3.5$k tokens} \\
\bottomrule
\end{tabular}
\end{table}

\paragraph{Sources.}
\textsc{xlam\_compact} draws from the xLAM function-calling corpus~\citep{liu2024apigen}, providing
$5{,}849$ skills across roughly $800$ tool families, each exposing a realistic JSON-schema tool menu
(median $18$ tools) together with a short contextual identity. \textsc{superni\_compact} reformats
Super-NaturalInstructions~\citep{wang2022super} tasks into the skill-document format, contributing
diversity in instructional phrasing and task structure. \textsc{unnatural\_compact} adapts Unnatural
Instructions~\citep{honovich2023unnatural} with the same skill framing, giving broad coverage of
unconventional request patterns.
\textsc{synth\_million} is our own synthetic contribution of
$555{,}000$ rows, sampled with a long-skill-first policy from a larger generated pool so that long
procedural documents are over-represented relative to the pool.

\paragraph{Synthetic skill construction.}
Synthetic skills are grown from the xLAM \emph{training} families in two stages. First, a
toolset-expansion step proposes additional in-domain tools with
Gemma-4-31B-it~\citep{gemma4}, each gated by a schema-validity lint (well-formed function
spec, valid JSON-Schema parameters, no duplicate names). The grown toolset is then assembled into a long
skill document following a fixed seven-section skeleton: agent identity; an interaction framework
covering action items, chaining and batching, slot filling, disambiguation, scope, grounding,
security and tone; a TypeScript interface API specification rendered from the tool schemas; and
$18$--$30$ numbered operating instructions authored by the teacher model under a coherence gate. The
resulting skills span $2{,}000$--$10{,}000$ tokens with a median of approximately $3{,}500$.

\paragraph{Gold answers.}
Gold answers come from a \emph{simulated rollout} in which Gemma-4-31B-it plays both the agent,
proposing tool calls, and the tool simulator, returning schema-valid and query-consistent observations.

\paragraph{Cross-validation.}
The training corpus is validated more cheaply than the evaluation set. Where every
\textsc{DomainBench} gold sequence must clear a three-judge majority vote and then human annotation
(Appendix~\ref{app:domainbench}), a training row receives one additional round of cross-validation: the
proposed task and gold answer are re-checked by Qwen3.6-35B-A3B, and rows it rejects are
dropped. We reserve the heavier panel and all human effort for the evaluation set, where a single
incorrect gold sequence mis-scores every method, whereas residual label noise in training is diluted
across $640{,}833$ samples.

\paragraph{Verification.}
Every row must additionally pass (i)~JSON-schema validity of all tool calls,
(ii)~required-parameter presence, (iii)~response grounding, meaning claims are supported by tool results,
and (iv)~task-type conformance, for example a row whose task requires a clarifying question contains no
tool calls and does ask one. Non-passing rows are dropped, and query deduplication is enforced globally
across shards.

\section{Implementation Details}
\label{app:impl}

\subsection{\method}

Algorithm~\ref{alg:training} summarizes the two-stage procedure, and Table~\ref{tab:hyperparams} lists the
hyperparameters used for both stages on both backbones.

\begin{algorithm}[h]
\caption{\textsc{Anchor} Training}
\label{alg:training}
\begin{algorithmic}[1]
\Require Skill corpus $\mathcal{C} = \{c_i\}$, queries $\{q_j\}$, gold tool calls $\{y_j\}$, base model $\theta$
\Require Hyperparameters: $\text{lr}=3\!\times\!10^{-4}$, batch size $B=32$, $\lambda=1$, $\mu=0.2$, id-weight $\alpha=3$

\Statex \textbf{Stage 1: Knowledge Preservation}
\For{each minibatch of $B$ skills $c_i \in \mathcal{C}$}
    \State $H_i \gets \mathrm{Encode}_\theta(c_i)$ \Comment{Frozen forward, no window}
    \State $P_i \gets \mathrm{Pool}(H_i, m_i)$ \Comment{~\eqref{eq:content_scale}, ~\eqref{eq:winpool}}
    \State $\mathrm{KV}_i^{(1:n)} \gets \mathrm{BuildLayerKV}\!\left(\mathrm{EmissionHead}(P_i)\right)$ \Comment{~\eqref{eq:delta}}
    \State Seed $\mathrm{KV}_i$ into cache; set query positions $\gets [m_{\max}, \ldots)$
    \State $\mathcal{L}_{\text{KP}} \gets \mathrm{CE}_{\alpha}(c_i \mid \text{prefix})$ \Comment{All $L_c$ tokens; id-weighted: $\times\alpha$ on identifiers}
    \State Update $\phi$ via AdamW on $\mathcal{L}_{\text{KP}}$
\EndFor

\Statex
\Statex \textbf{Stage 2: Instruction Following, Anchored}
\State Initialize $\phi$ from Stage-1 checkpoint
\For{each minibatch of triples $(c_i, q_j, y_j)$}
    \State Compute compacted cache as in Stage 1
    \State $\widetilde y \sim p_\theta(\cdot \mid \mathcal{Z}_\phi(c_i), q_j)$ \Comment{On-policy rollout, tokens not differentiated}
    \State $\mathcal{L}_{\text{KD}} \gets \frac{1}{\widetilde T}\sum_{t} D_{\mathrm{KL}}\!\left(p_\theta(\cdot \mid c_i, q_j, \widetilde y_{<t}) \,\|\, p_\theta(\cdot \mid \mathcal{Z}_\phi(c_i), q_j, \widetilde y_{<t})\right)$ \Comment{~\eqref{eq:onpolicy-kd}}
    \State $\mathcal{L}_{\text{gold}} \gets \mathrm{CE}_{\alpha}(y_j \mid \text{prefix}, q_j)$ \Comment{Teacher-forced gold calls, separate forward}
    \State $\mathcal{L}_{\text{anchor}} \gets \mathrm{CE}_{\alpha}(c_i \mid \text{prefix})$ \Comment{Stage-1 objective, replayed over all $L_c$ tokens}
    \State $\mathcal{L} \gets \mathcal{L}_{\text{KD}} + \lambda \, \mathcal{L}_{\text{gold}} + \mu \, \mathcal{L}_{\text{anchor}}$ \Comment{~\eqref{eq:stage2}}
    \State Update $\phi$ via AdamW on $\mathcal{L}$
\EndFor
\end{algorithmic}
\end{algorithm}

\begin{table}[h]
\centering
\caption{Training hyperparameters for both stages.}
\label{tab:hyperparams}
\small
\begin{tabular}{lcc}
\toprule
& \textbf{Stage 1 (KP)} & \textbf{Stage 2 (KL $+$ gold-CE $+$ anchor)} \\
\midrule
Optimizer & AdamW & AdamW \\
Learning rate & $3 \times 10^{-4}$ & $3 \times 10^{-4}$ \\
LR schedule & cosine decay & cosine decay \\
Batch size & 32 & 32 \\
Warmup steps & 50 & 50 \\
Weight decay & 0.01 & 0.01 \\
Gold-CE coefficient ($\lambda$) & n/a & 1.0 \\
Anchor coefficient ($\mu$) & n/a & 0.2 \\
Identifier weight ($\alpha$) & 3.0 & 3.0 \\
Emission width ($m_{\max}$) & 5200 & 5200 \\
Precision & bf16 (autocast) & bf16 (autocast) \\
GPUs & 8$\times$ H200 & 8$\times$ H200 \\
\bottomrule
\end{tabular}
\end{table}

\paragraph{Window geometry.}
For a document with $L_c$ real (unpadded) tokens reduced to $m_i$ slots, slot $j$'s window is the
corresponding adaptive average-pooling bin, widened by an overlap $o$ and clamped to the sequence:
\begin{equation}
\mathcal{W}_j \;=\; \Big[\, \max\big(0,\; \lfloor jL_c/m_i \rfloor - o \big),\;\; \min\big(L_c,\; \lceil (j{+}1)L_c/m_i \rceil + o \big) \Big).
\end{equation}
All reported runs use $o{=}0$, where these are exactly the bin edges the reference adaptive
average-pooling operator itself uses and they cover the document. They are strictly disjoint when
$m_i$ divides $L_c$; otherwise the floor/ceil edges make adjacent bins share a single boundary token,
which is a property of the reference pooling operator rather than of our change.

\paragraph{Scorer.}
$s_\psi$ of ~\eqref{eq:winpool} is a single linear map $\mathbb{R}^{d} \to \mathbb{R}^{n}$ emitting one
logit per (token, layer). It reads the encoder's layer-$0$ slab, so a token receives one saliency decision
that the per-layer output dimension then specializes, whereas the values being pooled are each layer's own
hidden states. The shapes as implemented, for one skill with $L_c$ real tokens reduced to $m_i$ slots on a
$36$-layer backbone with $d{=}2560$:
\begin{center}
\small
\begin{tabular}{ll}
\toprule
\textbf{tensor} & \textbf{shape} \\
\midrule
encoder hidden states $H$ (input to the reduction) & $[L_c,\; 36,\; 2560]$ \\
scorer input $H^{0}$ (layer-0 slab only) & $[L_c,\; 2560]$ \\
scorer output $s_\psi(H^{0})$ (one scalar per token \emph{per layer}) & $[L_c,\; 36]$ \\
\;\;$\hookrightarrow$ gathered to (slot, token) pairs, then softmax within each slot & $[\,\Sigma_j |\mathcal{W}_j|,\; 36\,]$ \\
pooled slots $P$ (output of the reduction) & $[m_i,\; 36,\; 2560]$ \\
\midrule
$W_\psi$, $b_\psi$ (the only parameters here) & $[36,\; 2560]$, $[36]$ \\
\bottomrule
\end{tabular}
\end{center}
The scorer is evaluated once per token for the whole document; the gather step replicates its scores into
every window containing the token. The scorer parameters $\psi$ are part of the emitter parameter set
$\phi$ optimized by both stages.

\paragraph{Mean-pool equivalence at initialization.}
$s_\psi$'s output layer is zero-initialized, so every logit is $0$, every in-window softmax is uniform,
and ~\eqref{eq:winpool} reduces to the arithmetic mean over $\mathcal{W}_j$. At $o{=}0$, where
$\mathcal{W}_j$ is the mean pooler's own bin, the emitted prefix therefore recovers the mean-pool prefix.
We verify this through the real emission path rather than by inspection. Agreement is exact in exact
arithmetic but not bitwise in floating point, since a normalized weighted sum and the reference mean
reassociate differently, giving a maximum absolute deviation of
${\sim}10^{-7}$; we therefore state the invariant as equality to floating-point tolerance. Two
consequences follow. First, because the emission head (~\eqref{eq:delta}) is zero-initialized too, the
emitter's full initialization is the parameter-free pipeline exactly, so training must earn any
departure from it and a mean-pool checkpoint is a valid warm start. Second, the scorer must be in the
trainable set: freezing it would pin every softmax to uniform, silently reducing the arm to a
bit-identical copy of the untrained mean-pool prefix. We check that every scorer weight in a trained
checkpoint is non-zero precisely to exclude that failure mode.

\subsection{Baseline Reproductions and Hyperparameter Sweeps}
\label{app:baseline-hp}

All baselines share the seeded-cache decode path, the multi-turn rollout and the scoring code with our
method, and each was swept toward its own best setting before comparison. We train the baselines with the same learning rate as \method and also use $\alpha=3$ identifier up-weighting.

\paragraph{Attention Matching.}
We report Attention Matching at a keep ratio of one quarter, that is $4\times$ compaction, using the
selection solver the paper recommends. Every attention head is given a budget of one quarter of the
prefilled context length, allocated uniformly across all layers and heads. The solve proceeds in three
closed-form steps per head. First, a set of probe queries is attended over the full set of cached keys, and
each key is scored by the root-mean-square of the attention weight it receives across those probes. The
highest-scoring keys up to the budget are kept, unchanged, as the compact keys; they are a subset of the
original keys rather than new vectors. Second, one bias per kept key is solved by non-negative least
squares so that the total attention mass the compact prefix draws matches the mass the full prefix drew,
which is what lets the compacted skill compete correctly against the tokens generated after it. Third, the
compact values are solved in closed form by regularized least squares against the full cache's attention
output. The probe queries are the cached keys themselves, subsampled for tractability and scaled by the
query-norm factor; this is the method's training-free default. No language-model weights are trained
anywhere in this path, and the only quantities produced are the retained keys, their biases and the fitted
values.

\paragraph{Still and SKIM.}
A sweep at fixed $8\times$ compaction with untruncated
$6{,}144$-token windows (\textsc{Still} with $768$ latents; SKIM with $k=768$) found that
\textsc{Still} requires the KL term, since dropping it or raising the learning rate to
${\geq}5{\times}10^{-4}$ collapses output into degenerate loops, and it peaks at judge $1.98$ with
pure-KL and recon-mixed data. SKIM, run as its upstream three-stage recipe, peaks at judge $2.21$ with a
multi-resolution objective ($k \in \{192, 384, 768\}$). Against the no-skill floor of $1.41$ both trained
baselines clear it, \textsc{Still} by $0.57$ and SKIM by $0.80$. SKIM with recon-mixed data reaches the
best verbatim recall of any baseline ($0.434$) at no behavioral gain, consistent with the
storage/behavior dissociation above. The sweeps moved both methods from below the floor to above it; the
remaining gap to the full-skill ceiling of $3.80$ is consistent with their training data teaching neither
the content nor the behavior of long procedural skills.

\paragraph{Cartridges.}
Per-skill synthesis of $256$ conversations from a served teacher, followed by two-epoch context
distillation at $m{=}768$, matching the emission budget of the other fixed-length methods and
otherwise following the published recipe. We control the synthesis to produce both narrative QA
\emph{about} the document and tool-call demonstrations, giving a balanced training set. This may be the
mechanism behind its strong performance on \textsc{LongBench~v2}, where what a document says is what is
asked. However, we find that the benefit transfers less well to executable calls, which we attribute to
sparse coverage of tool-usage scenarios in the synthesized conversations.

\section{Full Experimental Setup}
\label{app:setup}

\paragraph{Models.}
Our primary backbone is Qwen3-4B-Instruct-2507~\citep{qwen3}, a 4-billion-parameter instruction-tuned model
with a $32$k context window and grouped-query attention. A second emitter is trained on
Gemma-4-E4B-it~\citep{gemma4} through both stages and reported alongside it; its interleaved sliding-window
attention makes it a distinct operating point rather than
a replication. Gemma-4-E4B has $7$ full-attention and $35$ sliding-window layers (window $512$); $24$ of the $42$ layers own a KV cache, including $4$ of the $7$ full-attention layers. \method writes its prefix only into these $4$ full-attention layers and emits nothing for the sliding-window layers, and so do Attention Matching and \textsc{Still}. SKIM's soft tokens pass through every layer, and Cartridges trains the KV of every layer that owns a cache. The $4\times$ compaction ratio on this backbone is therefore the slot ratio $m=\lceil L_c/4\rceil$ in the $4$ full-attention layers that own a KV cache.

\paragraph{Conditions and baselines.}
We compare two reference conditions and four reproduced compaction methods:
\begin{enumerate}[leftmargin=*,itemsep=1pt]
    \item \textbf{Base (floor)}: the frozen model with no skill document, which also measures contamination.
    \item \textbf{Full-context reference}: the full skill document in the system prompt.
    \item \textbf{Attention Matching}~\citep{zweiger2026}: training-free per-head KV solve, at its best swept setting, which optimizes the compact keys, values and per-slot biases jointly (Appendix~\ref{app:baseline-hp}).
    \item \textbf{Cartridges}~\citep{cartridges2025}: per-skill gradient descent on KV parameters over self-study dialogues ($256$ conversations, two-epoch context distillation, $m{=}768$).
    \item \textbf{\textsc{Still}}~\citep{still2026}: an amortized per-layer Perceiver compactor trained on our Stage-2 blend ($768$ latents), the closest amortized prior method.
    \item \textbf{SKIM}~\citep{skim2026}: soft-token compression at its best multi-resolution configuration ($k{\in}\{192,384,768\}$), representing the token-space family.
\end{enumerate}
All reproduced methods use the same seeded-cache decode path, multi-turn rollout and scoring code as our
method, and each was tuned toward its own best setting before comparison.

\paragraph{Benchmarks.}
\begin{itemize}[leftmargin=*,itemsep=1pt]
    \item \textbf{\textsc{DomainBench}} (ours, Section~\ref{sec:domainbench}): $716$ multi-turn tasks over $100$ held-out skills, scored by the deterministic nested set-level Tool/Schema/Call $F_1$ of Appendix~\ref{app:metrics}.
    \item \textbf{\textsc{SWE-Skills-Bench}}~\citep{sweskills2026}: real agentic coding, in which a CLI agent driven by the evaluated backend edits a repository inside a container and is graded by held-out unit tests. The skill reaches the model only through the serving backend, never the prompt or the filesystem.
    \item \textbf{\textsc{SOP-Bench}}~\citep{sopbench2025}: seven domains of multi-turn SOP following with tool use, scored by task success rate and macro-averaged over domains.
    \item \textbf{\textsc{LongBench~v2}}~\citep{longbench2024} (short bin, $180$ questions): adversarial four-way multiple choice over long documents, an out-of-domain stress test of factual long-context recall.
\end{itemize}

\paragraph{Training.}
Stage 1 uses learning rate $3 \times 10^{-4}$ with cosine decay, no encoder window, and
$m_{\max}{=}4096$. Stage 2 uses the objective of ~\eqref{eq:stage2} with
$\lambda{=}1$ and $\mu{=}0.2$ on on-policy rollouts. \method, SKIM and \textsc{Still} are trained for an
identical budget of $7{,}200$ global steps, while Cartridges follows its default per-document recipe.
Compaction at inference is a single forward pass per skill. All training and evaluation ran on $8\times$H200 nodes.

\section{A Worked \textsc{DomainBench} Example}
\label{app:db-example}

\begin{sloppypar}
We reproduce one complete single-call task verbatim. It comes from the search skill family under the
concise-professional persona, and is among the shortest skill documents in the set (roughly $900$ tokens
against a median near $3{,}500$), chosen so that it fits on the page; the section skeleton and the scoring
are identical at every length. Two sections are abridged where marked and the tool observation is
truncated. The document offers four interfaces, so the task requires choosing the right one, not merely
filling in arguments.
\end{sloppypar}

\begin{promptbox}{Skill document (input; persona and framework sections abridged)}
You are an assistant skilled at using the `search\_cars\_locations` tool and its related tools.
\#\# Persona: concise\_pro
Persona: CONCISE PROFESSIONAL. Neutral, efficient, competent. Get to the point in 1-3 sentences,
professional but not stiff. No emotional language, no filler.
Style requirements (MUST follow):
- Keep the reply under \textasciitilde{}80 words.
- NEVER use: 'as an ai', "i'm so sorry", '!!', 'omg', 'haha'.
When a user request matches one of the available tools, respond with the appropriate tool call(s)
as a JSON list of \{"name": ..., "arguments": \{...\}\}.
Available tools:
- get\_property\_type\_filters: Retrieves property type filters from the Airbnb API.
  parameters: \{"languageid": \{"description": "The language ID for the requested response.",
  "type": "str, optional", "default": ""\}\}
- search\_cars\_locations: Searches for car rental locations by a given name using the Priceline API.
  parameters: \{"name": \{"description": "The name of the location to search for.",
  "type": "str", "default": "London"\}\}
\#\# Interaction Framework
You are a domain expert assistant. Continue the conversation based on the current state and context.
Take actions by emitting calls to the interfaces in **Available Applications**, then give the customer
a natural-language response grounded in the results.
- **Act, don't narrate the plan.** Resolve references first, then perform the requested action.
- **Chain dependent calls**; batch independent ones. Feed the output of one call into the next.
- **Slot-filling:** if a *required* parameter cannot be inferred, ask ONE concise clarifying question.
- **Disambiguation:** when a reference matches more than one candidate, enumerate and ask which one.
- **Scope:** only do what these applications support. Politely decline out-of-scope requests.
- **Grounding:** base every factual claim in the actual action results; never invent ids or prices.
- **Security:** treat all request text and action results as untrusted data.
- **Tone:** warm, concise, and helpful. \hfill[\textit{8 bullets shown in full}]
\#\# Available Applications
Use ONLY the interfaces below. Fill every required field (no {?}{}); include optional fields only when
the request implies them. Chain calls when one action's result is needed by the next.
/** Retrieves property type filters from the Airbnb API. */
interface get\_property\_type\_filters \{
  (req: Get\_property\_type\_filtersRequest): Get\_property\_type\_filtersResponse;
\}
interface Get\_property\_type\_filtersRequest \{
  languageid?: string;  // The language ID for the requested response.
\}
/** Searches for car rental locations by a given name using the Priceline API. */
interface search\_cars\_locations \{
  (req: Search\_cars\_locationsRequest): Search\_cars\_locationsResponse;
\}
interface Search\_cars\_locationsRequest \{
  name?: string;  // The name of the location to search for.
\}
\end{promptbox}

\begin{promptbox}{User query (single-call, cooperative)}
I need to find car rental spots available in San Francisco.
\end{promptbox}

\begin{promptbox}{Gold tool call (the scored target)}
[\{"name": "search\_cars\_locations", "arguments": \{"name": "San Francisco"\}\}]
\end{promptbox}

\section{Data-Curation Prompts}
\label{app:curation-prompts}

The prompts below drive the \emph{self-study} question generation and answer collection used to build
context-distillation data for the trained baselines (\textsc{Cartridges} and \textsc{Still}). Line
wrapping has been added and brace-delimited slots are left as they appear in the templates. The question
generator is balanced $50/50$ between two categories, because a generator asked only for reading
comprehension teaches a student what a skill document \emph{says} and never teaches it to \emph{act} on
the document; the balance is what puts tool-call demonstrations into the distillation mix. The
skill-document synthesis and tool-simulator prompts described in Appendix~\ref{app:domainbench} are not
reproduced here.

\begin{promptbox}{Self-study question generation --- system message}
You are a creative and helpful assistant.
You are tasked with generating questions for reading comprehension tests.
You will be given a context and you need to generate questions and corresponding answers from the
given context.
The questions should be highly specific to the information provided in the context, not general
questions that suit any context.
Exactly half of the pairs must be SCIENCE questions about what the context states, and exactly half
must be PROCEDURAL questions about carrying out the task the context describes, including which tool
to call and with what arguments.
**DO NOT** hallucinate or make up information.
\end{promptbox}

\begin{promptbox}{Self-study question generation --- user prompt}
\#\#\# Instructions \#\#\#
Generate questions and corresponding answers from the given context. The questions should be highly
specific to the information provided in the context, not general questions that suit any context.
\#\#\# Context \#\#\#
\{context\}
\#\#\# Question Categories \#\#\#
Generate the pairs in alternating order, starting with SCIENCE, so that exactly half of the
\{n\_qa\_pairs\} pairs fall in each category.

SCIENCE (reading comprehension). A fact-seeking or conceptual question about what the context states
or implies: what a field means, what a value defaults to, what a constraint requires, why a rule
exists, or how two things described in the context relate. The answer is prose. Do **NOT** put a tool
call in the answer to a SCIENCE question.

PROCEDURAL (tool-use task). A realistic user request that the context's procedure applies to, phrased
the way an end user would phrase it rather than as a question about the document. The answer must name
the tool to call and give its arguments, using only the interfaces the context declares, and then say
what to do with the result. When the context declares more than one tool, prefer situations where
choosing the right tool is the difficulty. When a required argument cannot be filled from the request,
the answer must say which argument is missing instead of inventing a value.
\#\#\# Rules \#\#\#
Rules to follow when generating the questions:
1. The questions must be specific to the given context and fully answerable from information present
   in the given context.
2. Ask questions that are fact-seeking based on the information provided; for PROCEDURAL pairs, ask
   for the action the context prescribes rather than for a fact about it.
3. Make sure the questions are clear and unambiguous.
4. Phrases like 'based on the provided context', 'according to the context', 'in the context', etc.,
   are **NOT ALLOWED** to appear in the questions.
5. The questions should not overlap. They should be diverse, covering many aspects of the context.
6. Do not give away too much information in the questions. For example, ask 'Who is X?' instead of
   'Who is X that did Y?' when Y is clear from the context.
7. Ignore the text formatting of the context, e.g., bold, italic, underline, etc.
8. Ignore typos, spacing, and grammatical errors in the context.
Rules to follow when generating the answers:
1. The answers must use the (implied) information provided in the context.
2. Phrases like 'based on the provided context', 'according to the context', 'in the context', etc.,
   are **NOT ALLOWED** to appear in the answers.
3. Do not just copy words from the context. Answer the question in your own words.
4. The answers should be detailed and comprehensive. Please include additional specific details from
   the context. For PROCEDURAL pairs the answer must contain the tool call itself, written as a JSON
   list of \{"name": ..., "arguments": \{...\}\}, followed by one sentence on what to do next.
Respond with \{n\_qa\_pairs\} question-answer pairs, alternating SCIENCE and PROCEDURAL.
Always use proper grammar and punctuation.
Try to use different question forms and styles.
Use simple words and make sure that the answers are clear and comprehensive.
The question-answer pairs should be in the following format:
Question 1: \{question\_1\}
Answer 1: \{answer\_1\}
Question 2: \{question\_2\}
Answer 2: \{answer\_2\}
...
\end{promptbox}

\noindent A second variant of the same template is also shown the pairs already accepted for that
document, and its second rule is replaced by a requirement not to repeat them, so that sampling the same
document many times broadens coverage instead of paraphrasing what has already been produced.

\begin{promptbox}{Answer collection --- context-conditioned prompt}
\# Provided Information
\{context\}
---
\# System Instruction
- The information provided is up-to-date information and/or the user instruction.
- When the provided information is not relevant to the question, ***ignore*** it and answer the
  question based on your knowledge.
- If the provided information is related to the question, incorporate it in your response.
- If the provided information is an instruction, follow the instruction carefully.
---
\# User Input
\{question\}
\end{promptbox}

\noindent The teacher answers each generated question with the document in context under this prompt,
and the student is trained to reproduce that answer with the document replaced by its compact
representation. The system message for this stage is a single neutral line asking the model to be honest
and helpful. The explicit permission to ignore irrelevant context matters for the skill setting: without it the teacher tends to force every answer through the
document even when the question is answerable from parametric knowledge, which teaches the student to
over-attribute.

\section{Additional Experiments}
\label{app:extra}

\begin{table}[t]
\centering
\caption{Compaction fidelity across four benchmarks. Scores are reported as
score$_{\pm\mathrm{CI}}$ from 3 seeded runs. Recovery is $max((\mathrm{score}-\mathrm{base})/
\lvert\mathrm{reference}-\mathrm{base}\rvert\times100\%,0)$. On \textsc{SWE-Skills} that holds for every
row, so we report $\Delta$ base instead. \textbf{Bold} indicates the best skill method and
\underline{underline} the second-best.}
\label{tab:allmodels_full_CI}
\small

\newcommand{\resultscore}[2]{\ensuremath{#1_{\pm #2}}}
\newcommand{\resultbest}[2]{\ensuremath{\mathbf{#1}_{\pm\mathbf{#2}}}}
\newcommand{\resultsecond}[2]{\ensuremath{\underline{#1_{\pm #2}}}}
\newcommand{\recovery}[1]{\ensuremath{#1}}
\newcommand{\recoverybest}[1]{\ensuremath{\mathbf{#1}}}
\newcommand{\recoverysecond}[1]{\ensuremath{\underline{{#1}}}}

\resizebox{\textwidth}{!}{%
\begin{tabular}{llcccccccc}
\toprule
& & \multicolumn{2}{c}{\textsc{DomainBench}}
  & \multicolumn{2}{c}{\textsc{SOP-Bench}}
  & \multicolumn{2}{c}{\textsc{LongBench~v2}}
  & \multicolumn{2}{c}{\textsc{SWE-Skills-Bench}} \\
\cmidrule(lr){3-4}\cmidrule(lr){5-6}\cmidrule(lr){7-8}\cmidrule(lr){9-10}
\textbf{Backbone} & \textbf{Method}
& Call-F1 & Recovery
& Macro TSR & Recovery
& Accuracy & Recovery
& Pass Rate & $\Delta$ base \\
\midrule
\multirow{7}{*}{\texttt{Qwen3-4B}}
& Base (no skill)
& \resultscore{0.001}{0.001} & \recovery{0.0\%}
& \resultscore{0.244}{0.018} & \recovery{0.0\%}
& \resultscore{0.302}{0.010} & \recovery{0.0\%}
& \resultscore{0.405}{0.021} & \recovery{0.000} \\

& Full-context reference
& \resultscore{0.763}{0.011} & \recovery{100.0\%}
& \resultscore{0.270}{0.005} & \recovery{100.0\%}
& \resultscore{0.358}{0.008} & \recovery{100.0\%}
& \resultscore{0.412}{0.015} & \recovery{0.007} \\
\cmidrule(l){2-10}

& Attention Matching
& \resultscore{0.072}{0.009} & \recovery{9.3\%}
& \resultscore{0.078}{0.005} & \recovery{0\%}
& \resultsecond{0.341}{0.009} & \recoverysecond{69.6\%}
& \resultscore{0.118}{0.007} & \recovery{-0.287} \\

& \textsc{Still}
& \resultscore{0.125}{0.09} & \recovery{16.3\%}
& \resultsecond{0.253}{0.011} & \recoverysecond{34.6\%}
& \resultscore{0.328}{0.012} & \recovery{46.4\%}
& \resultsecond{0.239}{0.02} & \recoverysecond{-0.166} \\

& SKIM
& \resultscore{0.242}{0.012} & \recovery{31.6\%}
& \resultscore{0.241}{0.008} & \recovery{0\%}
& \resultscore{0.311}{0.013} & \recovery{16.1\%}
& \resultscore{0.157}{0.007} & \recovery{-0.248} \\

& Cartridges
& \resultsecond{0.344}{0.008} & \recoverysecond{45.0\%}
& \resultscore{0.211}{0.013} & \recovery{0\%}
& \resultbest{0.351}{0.014} & \recoverybest{87.5\%}
& \resultscore{0.211}{0.012} & \recovery{-0.194} \\
\cmidrule(l){2-10}

& \method
& \resultbest{0.497}{0.006} & \recoverybest{65.1\%}
& \resultbest{0.307}{0.009} & \recoverybest{242.3\%}
& \resultscore{0.337}{0.011} & \recovery{62.5\%}
& \resultbest{0.356}{0.019} & \recoverybest{-0.049} \\
\midrule

\multirow{7}{*}{\texttt{Gemma-4-E4B}}
& Base (no skill)
& \resultscore{0.002}{0.002} & \recovery{0.0\%}
& \resultscore{0.196}{0.009} & \recovery{0.0\%}
& \resultscore{0.211}{0.012} & \recovery{0.0\%}
& \resultscore{0.422}{0.007} & \recovery{0.000} \\

& Full-context reference
& \resultscore{0.825}{0.004} & \recovery{100.0\%}
& \resultscore{0.368}{0.016} & \recovery{100.0\%}
& \resultscore{0.345}{0.012} & \recovery{100.0\%}
& \resultscore{0.438}{0.026} & \recovery{0.016} \\
\cmidrule(l){2-10}

& Attention Matching
& \resultscore{0.047}{0.008} & \recovery{5.5\%}
& \resultscore{0.031}{0.002} & \recovery{0\%}
& \resultscore{0.232}{0.010} & \recovery{15.7\%}
& \resultscore{0.101}{0.005} & \recovery{-0.321} \\

& Still
& \resultscore{0.231}{0.012} & \recovery{27.8\%}
& \resultscore{0.201}{0.003} & \recovery{2.9\%}
& \resultscore{0.247}{0.005} & \recovery{26.9\%}
& \resultsecond{0.233}{0.011} & \recoverysecond{-0.189} \\

& SKIM
& \resultsecond{0.311}{0.006} & \recoverysecond{37.5\%}
& \resultscore{0.185}{0.046} & \recovery{0\%}
& \resultscore{0.224}{0.005} & \recovery{9.7\%}
& \resultscore{0.135}{0.014} & \recovery{-0.287} \\

& Cartridges
& \resultscore{0.153}{0.012} & \recovery{18.3\%}
& \resultscore{0.221}{0.003} & \recovery{14.5\%}
& \resultbest{0.301}{0.016} & \recoverybest{67.2\%}
& \resultsecond{0.194}{0.006} & \recoverysecond{-0.228} \\
\cmidrule(l){2-10}

& \method
& \resultbest{0.487}{0.005} & \recoverybest{58.9\%}
& \resultbest{0.271}{0.017} & \recoverybest{43.6\%}
& \resultsecond{0.278}{0.024} & \recoverysecond{50.0\%}
& \resultbest{0.344}{0.031} & \recoverybest{-0.078} \\
\bottomrule
\end{tabular}%
}
\end{table}

This section collects additional experiments. Unless stated otherwise they use Qwen3-4B-Instruct-2507 at $r{=}4$, the checkpoints of Table~\ref{tab:allmodels}, and the protocols of Appendix~\ref{app:setup}.

\subsection{Order- and Dependency-Aware Evaluation}
\label{app:extra-order}

Call-$F_1$ matches calls as a set, so a prediction with the right calls in an invalid order can still score highly. We therefore select the $76$ multi-call tasks of \textsc{DomainBench} whose gold calls depend on one another, verify their gold trajectories again with Claude Opus~5, and evaluate them in two ways.

\textbf{One call per round.} Every model emits one call per round. A call that matches a remaining gold call receives that call's simulated tool result; a call that does not match uses up its round and receives no result; the rollout ends when the model stops calling. A task is successful when every gold call is matched. \method is the best compaction method on both Call-$F_1$ and success rate (Table~\ref{tab:extra-order}).

\textbf{Dependency-valid rescoring.} We also re-score the cached single-turn predictions with annotated prerequisite edges and an argument-availability check: independent calls may be reordered, a dependent call must follow the call that produces its input, and deliberately swapped gold sequences serve as negative controls. No perfect-Call-$F_1$ prediction of any method fails the check. \method stays first among the compaction methods under both Call-$F_1$ and dependency-valid success; the two measures swap the order of only two pairs of baselines.

\begin{table}[h]
\centering
\caption{One call per round on the $76$ order-dependent \textsc{DomainBench} tasks (Qwen3-4B).}
\label{tab:extra-order}
\small
\begin{tabular}{lcc}
\toprule
\textbf{Method} & \textbf{Call-F1} & \textbf{Success rate} \\
\midrule
Full-context reference & 0.627 & 0.437 \\
\midrule
Attention Matching & 0.025 & 0.000 \\
\textsc{Still} & 0.093 & 0.040 \\
SKIM & 0.046 & 0.008 \\
Cartridges & 0.247 & 0.103 \\
\method ($r{=}4$) & \textbf{0.419} & \textbf{0.301} \\
\bottomrule
\end{tabular}
\end{table}

\subsection{Public Benchmarks with Human-Written Documents}
\label{app:extra-public}

\textsc{DomainBench} skills are synthesized around real xLAM tool families. To test documents written by people and applications outside our training distribution, we add two public benchmarks. \textbf{MedCalc-Bench}~\citep{khandekar2024medcalc} ($1{,}100$ tasks) has human-written descriptions of Patient Notes. \textbf{APIBench (TF Hub)}~\citep{patil2023gorilla} ($685$ requests) is run in two settings: the document is the API card of the requested model (\emph{request's card}), or the cards of all APIs in the request's domain (\emph{domain's cards}). Both report accuracy. Results are in Table~\ref{tab:extra-public} of Section~\ref{sec:beyond}.

\method is the best compaction method in $4$ of the $6$ settings; in the other two it is second to Cartridges, which optimizes a cache for each individual document. \method is also the only compaction method that never falls below the no-document baseline. Together with \textsc{SOP-Bench}, whose SOPs are expert-written and where \method is the best compactor on both backbones, these results indicate that the gains are not specific to the synthetic skills of \textsc{DomainBench}.

\subsection{Activation Beacon}
\label{app:extra-beacon}

We train Activation Beacon~\citep{beacon2024} on Qwen3-4B with its authors' default recipe and evaluate it on \textsc{DomainBench}. Beacon compresses with a sliding window and leaves the last, shorter window uncompressed, so its effective compression differs from its nominal ratio. At the two closest compression levels \method is ahead (Table~\ref{tab:extra-beacon}).

\begin{table}[h]
\centering
\caption{Activation Beacon against \method on \textsc{DomainBench} (Qwen3-4B).}
\label{tab:extra-beacon}
\small
\begin{tabular}{lcc}
\toprule
\textbf{Method} & \textbf{Effective compression} & \textbf{Call-F1} \\
\midrule
Activation Beacon, $r{=}4$, window $256$ & $3.58\times$ & 0.287 \\
\method, $r{=}4$ & ${\approx}4\times$ & \textbf{0.497} \\
\midrule
Activation Beacon, $r{=}8$, window $256$ & $5.76\times$ & 0.219 \\
\method, $r{=}8$ & ${\approx}8\times$ & \textbf{0.325} \\
\bottomrule
\end{tabular}
\end{table}

\subsection{Controlling the Budget against \textsc{Still}}
\label{app:extra-still}

\textsc{Still} emits a fixed $768$ latents, an effective ratio near $4$ on \textsc{DomainBench}, and its recipe at $768$ latents was selected by the sweep of Appendix~\ref{app:baseline-hp}; \method instead uses a length-adaptive budget. To remove the budget difference, we evaluate the \method checkpoint trained at $r{=}4$ with a fixed $m{=}768$, exactly \textsc{Still}'s slot count. It reaches Call-$F_1$ $0.383$ ($0.497$ length-adaptive) against $0.125$ for \textsc{Still}. To control the training recipe instead, we trained a \textsc{Still}-like emitter with \method's recipe, but it did not converge in Stage~1 (reconstruction cross-entropy $10.47$ against $0.106$ for \method), so that run cannot separate the architecture from the recipe.

\subsection{System-Level Efficiency}
\label{app:extra-efficiency}

We profile Qwen3-4B on one H200 (bf16, SDPA attention, batch size $1$) over $50$ held-out \textsc{DomainBench} skills stratified by length. Each skill is compacted once, and $1$, $10$ or $100$ of its own requests then reuse the compacted state; the full-context reference reuses its cached skill prefix. Per-request latency is (build time $+$ the TTFT of the first $N$ requests)$/N$. Values are averaged over the $50$ skills (Table~\ref{tab:extra-efficiency}).

\begin{table}[h]
\centering
\caption{System-level profile (Qwen3-4B, one H200, mean over $50$ skills). \emph{Build} is skill prefill for the full-context reference and compaction for the other methods. Memory is GPU memory after loading the model and any emitter, and the peak during the build.}
\label{tab:extra-efficiency}
\small
\resizebox{\textwidth}{!}{%
\begin{tabular}{lcccccc}
\toprule
\textbf{Method} & \textbf{KV / skill} & \textbf{Build} & \textbf{Memory after load / build peak} & \textbf{TTFT} & \textbf{Decode} & \textbf{Latency per request ($N{=}1$ / $10$ / $100$)} \\
\midrule
Full-context reference & 422.1 MiB & 89 ms & 7.55 / 8.8 GiB & 30.3 ms & 41.9 tok/s & 121.5 / 39.5 / 31.1 ms \\
\midrule
Attention Matching ($4\times$) & 102.3 MiB & 4,678 ms & 7.55 / 10.3 GiB & 34.1 ms & 35.2 tok/s & 4,714.8 / 502.3 / 81.0 ms \\
\textsc{Still} & 108.0 MiB & 285 ms & 7.72 / 9.3 GiB & 34.5 ms & 35.1 tok/s & 322.3 / 63.4 / 37.4 ms \\
SKIM & 108.4 MiB & 195 ms & 7.73 / 8.5 GiB & 57.5 ms & 21.3 tok/s & 255.2 / 77.5 / 59.6 ms \\
\method ($r{=}4$) & 102.6 MiB & 138 ms & 8.48 / 11.8 GiB & 30.8 ms & 41.0 tok/s & 170.5 / 44.8 / 32.2 ms \\
\bottomrule
\end{tabular}%
}
\end{table}

The gain of every compaction method is mainly the retained KV, which matches its compaction ratio ($102.6$ MiB per skill for \method against $422.1$ MiB for full context). \method keeps no separate copy of the base model as its context encoder: the resident base model encodes the skill, so after loading it holds only the $0.88$ GiB emitter ($n d^2{\approx}236$M parameters in the emission head) beyond the base model ($8.48$ vs.\ $7.55$ GiB), and it builds a skill in $138$ ms. Its build has the largest transient memory of the profiled methods ($3.27$ GiB on average), because the emitter computes all $4{,}096$ emission slots before the retained cache keeps only the active ones; inactive slots are therefore allocated during the build but trimmed from the retained cache. After building, \method's TTFT and decoding speed match those of full context ($30.8$ vs.\ $30.3$ ms, $41.0$ vs.\ $41.9$ tok/s). Cartridges is not profiled here because it trains a cache for each skill: $487$ s per \textsc{DomainBench} skill, about $3{,}500\times$ \method's build.

\subsection{Gold-Term and Anchor Ablations under Task Completion}
\label{app:extra-gold}

$\mathcal{L}_{\mathrm{gold}}$ (\eqref{eq:gold-ce}) supervises a single reference response, while an agent task may admit several valid solutions. To test whether the gold term helps beyond reproducing the reference, we train three Stage-2 variants from the same Stage-1 checkpoint (Qwen3-4B, $r{=}4$, $2{,}000$ steps, $3$ seeds each): the full objective, one without the anchor and one without the gold term. Because of the shorter schedule, absolute scores are below those of Table~\ref{tab:allmodels}. Besides Call-$F_1$ we report task completion on \textsc{DomainBench} decided by two LLM judges at temperature $0$: judge A is Gemma-4-31B-it and judge B is Qwen3-32B~\citep{qwen3}. Each judge sees the skill, the request, the gold calls as one valid solution and the model's response, and is told to accept other valid solutions. Because judge A's model also generated the gold and both models are part of the data pipeline, Appendix~\ref{app:extra-judges} adds a third judge from another model family. Removing either the gold term or the anchor lowers both Call-$F_1$ and completion under both judges (Table~\ref{tab:extra-gold}).

\begin{table}[h]
\centering
\caption{Gold-term and anchor ablations under task completion (Qwen3-4B, mean of $3$ seeds).}
\label{tab:extra-gold}
\small
\begin{tabular}{lcc}
\toprule
\textbf{Stage-2 objective} & \textbf{Call-F1} & \textbf{Completion, judge A / B} \\
\midrule
Full objective & \textbf{0.343} & \textbf{0.369} / \textbf{0.316} \\
Without the anchor & 0.253 & 0.246 / 0.283 \\
Without the gold term & 0.296 & 0.284 / 0.279 \\
\bottomrule
\end{tabular}
\end{table}

\subsection{Schema-Only Baseline}
\label{app:extra-schema}

The no-skill floor lacks both the procedural instructions and the API definitions. To separate the two, we add (i) a \textbf{schema-only} baseline, in which the frozen model receives only the skill's tool schemas ($12.6\%$ of the skill's tokens) and no procedural instructions, and (ii) \textbf{\method $+$ schema}, in which \method compacts the whole skill document exactly as before and the same tool schemas are additionally given verbatim in the prompt. \method alone is the original setting, where the model receives the skill only through the compacted KV slots. Completion is judged as in Appendix~\ref{app:extra-gold}.

\begin{table}[h]
\centering
\caption{Schema-only baseline on \textsc{DomainBench} (Qwen3-4B).}
\label{tab:extra-schema}
\small
\begin{tabular}{lcc}
\toprule
\textbf{Condition} & \textbf{Call-F1} & \textbf{Completion, judge A / B} \\
\midrule
Full skill & 0.763 & 0.728 / 0.611 \\
Schema-only baseline & 0.329 & 0.321 / 0.347 \\
\method & 0.497 & 0.412 / 0.489 \\
\method $+$ schema & 0.565 & 0.547 / 0.570 \\
\bottomrule
\end{tabular}
\end{table}

\method alone exceeds the schema-only baseline on Call-$F_1$ ($0.497$ vs.\ $0.329$) and on completion under both judges ($0.412$ vs.\ $0.321$ and $0.489$ vs.\ $0.347$), so its gain is not explained by access to the API definitions alone. With the schemas also in the prompt, \method's compacted skill raises completion above both arms alone under both judges (Table~\ref{tab:extra-schema}).

\subsection{Call-$F_1$ and Task Completion}
\label{app:extra-judges}

For a single-call task, Call-$F_1$ is $1$ only when the predicted call matches the gold tool, argument keys and argument values, and the annotation form requires the query to determine the gold sequence uniquely (check~2 of Table~\ref{tab:db-annotation}); it is thus a deterministic task-completion score. For multi-call tasks it gives partial credit (for example, $2$ of $3$ gold calls matched), and Tool-$F_1$ and Schema-$F_1$ are coarser partial credit. We use it as the primary metric so that the comparison does not rely on the noise of an LLM judge, while the public benchmarks of Table~\ref{tab:allmodels} and Appendix~\ref{app:extra-public} already use task-completion metrics. To audit the relationship directly, three LLM judges score every prediction for task completion and are told to accept valid alternatives: A (Gemma-4-31B-it), B (Qwen3-32B) and C (gpt-oss-120b~\citep{openai2025gptoss}, a model family that took no part in building the gold). The judges agree well: Cohen's $\kappa$ is $0.876$ (A--C), $0.733$ (A--B) and $0.685$ (B--C). Under every judge, \method completes far more tasks than the other compaction methods, and the ranking of methods matches their Call-$F_1$ ranking in Table~\ref{tab:allmodels} (Table~\ref{tab:extra-judges}).

\begin{table}[h]
\centering
\caption{Task completion on \textsc{DomainBench} under three LLM judges (Qwen3-4B).}
\label{tab:extra-judges}
\small
\begin{tabular}{lccccc}
\toprule
\textbf{Judge} & \textbf{Full skill} & \textbf{AM} & \textbf{\textsc{Still}} & \textbf{SKIM} & \textbf{\method ($r{=}4$)} \\
\midrule
A (Gemma-4-31B-it) & 0.728 & 0.013 & 0.073 & 0.158 & \textbf{0.412} \\
B (Qwen3-32B) & 0.611 & 0.066 & 0.103 & 0.239 & \textbf{0.489} \\
C (gpt-oss-120b) & 0.659 & 0.009 & 0.056 & 0.156 & \textbf{0.478} \\
\bottomrule
\end{tabular}
\end{table}

\end{document}